\documentclass[lettersize,journal]{IEEEtran}
\usepackage{amsmath,amsfonts,amssymb}
\usepackage{algorithmic}
\usepackage{algorithm}
\usepackage{array}
\usepackage[caption=false,font=footnotesize,labelfont=rm,textfont=rm]{subfig}
\usepackage{textcomp}
\usepackage{stfloats}
\usepackage{url}
\usepackage{verbatim}
\usepackage{graphicx}
\usepackage{cite}
\usepackage{hyperref}
\usepackage{xcolor}  
\usepackage{booktabs,multirow,colortbl}
                 
                 \newcommand{\best}[1]{\textbf{#1}}
                 \newcommand{\second}[1]{\underline{#1}}

\definecolor{steelblue}{RGB}{70,130,180}
\begin{document}

\title{FedDAP+: Reliability-Aware Domain-Specific Prototype Learning for Federated Learning}
\author{Huy Q. Le, Loc X. Nguyen, Yu Qiao,
Eui-Nam Huh,\IEEEmembership{~Senior~Member,~IEEE}, Seong Tae Kim,\IEEEmembership{~Member,~IEEE}, \\ and Choong Seon Hong,\IEEEmembership{~Fellow,~IEEE}%
\thanks{Huy Q. Le and Seong Tae Kim are with the G-LAMP Nexus Institute, Kyung Hee University, Yongin-si 17104, Republic of Korea (e-mail: \{quanghuy69, st.kim\}@khu.ac.kr).}%
\thanks{Loc X. Nguyen and Eui-Nam Huh are with the Department of Computer Science and Engineering, School of Computing, Kyung Hee University, Yongin-si 17104, Republic of Korea (e-mail: \{xuanloc088, johnhuh\}@khu.ac.kr).}%
\thanks{Choong Seon Hong is with the School of Computing, Kyung Hee University, Yongin-si 17104, Republic of Korea (email: cshong@khu.ac.kr).}
\thanks{Yu Qiao is with the School of Information Science and Engineering and Zhejiang Key Laboratory of Digital Fashion and Data Governance, Zhejiang Sci-Tech University, Hangzhou 310018, China (email: qiaoyu1002@gmail.com).}
\thanks{Corresponding authors: Eui-Nam Huh, Seong Tae Kim, and Choong Seon Hong.}%
}

% \markboth{IEEE TRANSACTIONS ON PATTERN ANALYSIS AND MACHINE INTELLIGENCE}%


\maketitle

\begin{abstract}

Federated learning (FL) enables multiple clients to collaboratively train a global model without sharing private data. However, clients in practical FL scenarios often collect data from different domains, leading to severe domain shift and degraded global model performance. In our conference work, we addressed this problem by constructing domain-specific prototypes to preserve domain semantics and guide local training. However, this approach assumes that every class is observed within each domain, which may not hold when clients have heterogeneous label distributions. The coexistence of domain and label heterogeneity introduces two major challenges. First, domain-specific prototypes may be missing or unreliable when the corresponding classes are absent or represented by only a few samples. Second, local classifiers tend to be biased toward locally dominant classes, resulting in biased global decision boundaries after model aggregation. To address these challenges,
we propose FedDAP+, which consists of two complementary components. First, we introduce a reliability-aware prototype refinement mechanism that reconstructs missing prototypes and refines unreliable ones on the server using same-class prototypes from other domains. Second, we introduce a prototype-guided classifier calibration that uses the refined prototypes as anchors to correct the biased classifiers and align decision boundaries across clients. These two components complement each other, as prototype refinement provides more reliable anchors for classifier calibration. Extensive experiments on DomainNet, Office-10, and PACS demonstrate the effectiveness of FedDAP+ under coupled domain and label heterogeneity.
\end{abstract}


\section{Introduction}
\label{sec:intro}
 
Federated Learning (FL) has been proposed as a decentralized machine learning paradigm that enables collaborative model training without sharing the private data~\cite{mcmahan2017communication,kairouz2021advances}. This privacy-preserving framework is particularly attractive in applications such as healthcare, mobile computing, and sensor networks, where data is inherently distributed~\cite{nguyen2022federated,lee2024federated}. A major challenge in FL is the non-independent and identically distributed (non-IID) nature of client data, which significantly degrades the performance and slows the convergence of the global model~\cite{li2022federated,ye2023heterogeneous}. Most existing studies address this challenge by focusing on \textit{label skew}, where clients have different label distributions but are assumed to share the same domain, i.e., the feature distribution for each class remains consistent across clients. However, in real-world scenarios, clients frequently possess data from distinct domains, due to differences in image styles, sensors, and environments. This leads to \textit{domain shift} where the feature distribution of the same class varies across clients.
 
To address domain shift, prototype learning has emerged as a promising solution~\cite{tan2022fedproto,huang2023rethinking,wang2024taming}, which facilitates knowledge sharing through lightweight class-wise feature representations. In our conference work, FedDAP~\cite{Le_2026_CVPR}, we observed that constructing a single global prototype per class overlooks domain-specific characteristics. Therefore, we constructed \textit{domain-specific} prototypes, one per class-domain pair, and aligned local features with prototypes from same domain while contrasting them with prototypes from other domains. This design preserves intra-domain semantics and improves the global model's generalization under domain shift.
 
Despite this progress, FedDAP assumes \textit{complete class coverage} within each domain, i.e., every class is observed by at least one client in each domain. However, in practice, clients differ not only in their domains but also in their label distributions, leading to \textbf{coupled domain and label heterogeneity}. Each client typically holds only a subset of classes, which varies across clients and domains. Under this setting, the original FedDAP formulation faces two major limitations.
 
\begin{figure*}[t]
	\centering
	\includegraphics[width=0.95\linewidth]{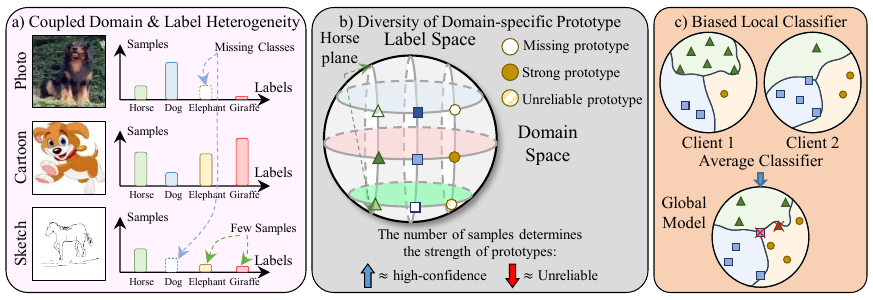}
\caption{Motivation of FedDAP+ under coupled domain and label heterogeneity.
(a) Clients exhibit different domain characteristics and imbalanced label distributions, resulting in missing or under-represented classes.
(b) Domain-specific prototypes become incomplete or unreliable when certain class-domain pairs are absent or supported by only a few samples, potentially affecting prototype-guided representation learning.
(c) Heterogeneous label distributions bias local classifiers toward dominant classes, and aggregating these classifiers may lead to distorted global decision boundaries.}
\label{fig:motivation} 
\end{figure*}

\textbf{First, the domain-specific prototypes become incomplete and unreliable.} As illustrated in Fig.~\ref{fig:motivation}(b), when no client in a domain observes a particular class, the corresponding class-domain prototype cannot be constructed. Moreover, a prototype estimated from only a few samples may not accurately represent the class in that domain. Since FedDAP relies on domain-specific prototypes to guide local training, missing prototypes provide no alignment targets, while unreliable prototypes may pull local features toward inaccurate representations. As label skew becomes more severe, both problems become more pronounced, limiting the effectiveness of prototype-guided feature learning.

\textbf{Second, the local classifiers become biased.} As illustrated in Fig.~\ref{fig:motivation}(c), each client trains its classifier using cross-entropy loss on data with a skewed label distribution. Well-represented classes receive abundant supervision, whereas rare or absent classes receive limited or no positive supervision. As a result, the learned classifier weights tend to favor locally dominant classes. Aggregating these biased local classifiers may distort the decision boundaries of the global model. Since this bias arises in the classifier head, it is not explicitly addressed by FedDAP, which focuses on feature-level alignment.

\begin{figure}[!t]
    \centering
\includegraphics[width=\columnwidth]{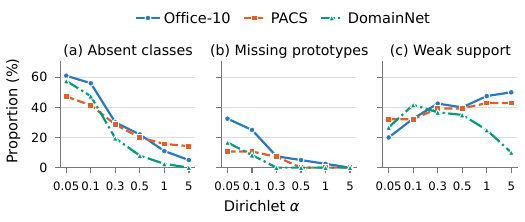}
    \caption{Class coverage and prototype reliability under varying label heterogeneity. (a) Locally absent classes. (b) Missing class--domain prototypes. (c) Weakly supported prototypes ($0<\rho_{c,d}<0.25$), where $\rho_{c,d}$ is defined in Eq.~\eqref{eq:rho}.}
    \label{fig:prototype_reliability}
\end{figure}

Fig.~\ref{fig:prototype_reliability} provides empirical evidence of these two challenges under varying degrees of label heterogeneity. At $\alpha=0.1$, 56\% of client--class pairs are absent on Office-10, resulting in limited supervision for local classifiers, while 25\% of class--domain prototypes are missing. Even under less severe label heterogeneity ($\alpha=0.5$), where all class--domain prototypes are available on PACS and DomainNet, 39.29\% and 35.00\% of the prototypes, respectively, are still supported by few samples relative to other domains. These results show that complete class coverage within each domain does not necessarily ensure reliable prototypes, while imbalanced local label distributions remain a challenge for classifier training.

To address these challenges, we propose \textbf{FedDAP+}, which extends domain-aware prototype learning to the setting of coupled domain and label heterogeneity. 
First, we introduce a \textit{reliability-aware prototype refinement} mechanism on the server to recover missing class-domain prototypes and refine weakly supported ones. 
For each class-domain pair, we reconstruct the prototype using same-class prototypes from other domains, weighted by their similarity to the target domain. We then combine the reconstructed and observed prototypes according to the reliability of the observed prototype.
In this way, well-supported prototypes are largely preserved, whereas unreliable or missing prototypes can benefit from relevant cross-domain information. 
Second, we introduce a \textit{prototype-guided classifier calibration} mechanism on the client, which uses the refined domain-specific prototypes as semantic anchors to calibrate the classifier weights. 
This provides additional guidance for classes that are rare or absent in local data, thereby alleviating the classifier bias caused by label heterogeneity. 
The two components complement each other, as prototype refinement provides more reliable semantic anchors for local classifier calibration.

% Our main contributions are summarized as follows:
% \begin{itemize}
%     \item We study domain-aware prototype learning under coupled domain and label heterogeneity, and identify two key challenges in this setting: incomplete or unreliable domain-specific prototypes and biased local classifiers.
    
%     \item We propose \textbf{FedDAP+}, which introduces reliability-aware prototype refinement to reconstruct missing prototypes and refine unreliable ones, and prototype-guided classifier calibration to reduce classifier bias by providing additional supervision for locally rare or absent classes.
    
%     \item We conduct extensive experiments on DomainNet, Office-10, and PACS under domain heterogeneity and different levels of label heterogeneity, demonstrating the effectiveness of FedDAP+ across heterogeneous settings.
% \end{itemize}

Our main contributions are summarized as follows:
\begin{itemize}
    \item We study domain-aware prototype learning under coupled domain and label heterogeneity, providing a deeper understanding of how label imbalance affects domain-specific prototype quality and local classifier learning. We identify two key challenges in this setting: incomplete or unreliable domain-specific prototypes and biased local classifiers.

    \item We propose FedDAP+, which introduces reliability-aware prototype refinement to reconstruct missing prototypes and refine unreliable ones, and prototype-guided classifier calibration to reduce classifier bias by providing additional supervision for locally rare or absent classes.

    \item We conduct extensive experiments on DomainNet, Office-10, and PACS under varying degrees of domain and label heterogeneity. Beyond performance comparisons, we provide systematic empirical analyses to justify the proposed refinement and calibration mechanisms and offer insights into their complementarity under coupled data heterogeneity.
\end{itemize}

% A preliminary version of this work, FedDAP~\cite{Le_2026_CVPR}, was presented at CVPR 2026 and focused on federated learning under domain shift with a shared label space. 
% This journal version substantially extends the preliminary work by considering simultaneous domain and label heterogeneity, introducing reliability-aware prototype refinement and classifier calibration to address the resulting prototype and classifier limitations, and expanding the experimental evaluation to different levels of label heterogeneity. 
% We further retain the original domain-shift setting to examine how FedDAP+ behaves when the additional label heterogeneity is absent.

A preliminary version of this work, FedDAP~\cite{Le_2026_CVPR}, was presented at CVPR 2026. 
The conference version focuses on federated learning under domain shift and introduces domain-specific prototypes together with domain-consistent prototype alignment and cross-domain prototype contrastive learning, assuming complete class coverage within each domain. This journal version provides three major extensions. 
\textit{First}, we extend the problem setting to coupled domain and label heterogeneity and analyze how label imbalance affects both the domain-specific prototype space and the local classifier. 
\textit{Second}, we introduce reliability-aware prototype refinement to reconstruct missing or weakly supported prototypes, together with prototype-guided classifier calibration to provide additional supervision for locally rare or absent classes. 
These components complement the prototype construction and dual-alignment objectives introduced in FedDAP. 
\textit{Third}, we broaden the experimental evaluation to different degrees of label heterogeneity on DomainNet, Office-10, and PACS, while retaining the original domain-shift setting for comparison.

\section{Related Work}
\label{sec:related}
 
\subsection{Heterogeneous Federated Learning}
A major challenge in FL is handling non-IID data, where clients have different label distributions or feature characteristics. To address this, several early studies focused on improving local training dynamics through regularization techniques~\cite{karimireddy2020scaffold,li2020federated_1,acar2021federated}, such as proximal objectives, control variates, or adaptive local optimization strategies that aim to reduce divergence between client and global models. On the server side, enhancements in model aggregation~\cite{reddi2021adaptive,Wang2020Federated} have also been proposed, including momentum-based and modular aggregation strategies to stabilize global updates. Another line of work specifically targets \textit{label heterogeneity}, where clients hold skewed or partial label distributions. Since a client trained with cross-entropy on a skewed label subset tends to over-favor its dominant classes, these methods rebalance the local objective through classifier calibration and logit adjustment. For example, Luo~\textit{et al.}~\cite{luo2021nofear} calibrate the classifier under non-IID data, Zhang~\textit{et al.}~\cite{zhang2022federated} calibrate the local logits to reduce the drift caused by label distribution skew, and more recent studies further explore logit calibration and long-tailed calibration in federated settings~\cite{zhang2025revisiting,shi2024clipguided}. However, these methodologies generally assume shared data domains among clients. In practice, client data often originates from different domains, introducing domain skew where semantic features of the same class vary significantly across clients due to differences in style and background. To handle such cases, more recent methods have incorporated domain-aware strategies, such as client-specific normalization layers, feature deskewing modules, fairness-aware aggregation, and data augmentation~\cite{li2021fedbn,wang2025federated,zhang2023federated,yan2025simple} to reduce bias introduced by domain divergence. Others have explored domain generalization approaches~\cite{liu2021feddg,le2024efficiently} that aim to learn representations robust to unseen domains, using attention mechanisms or domain-invariant feature modeling. Most of these methods, however, address domain and label heterogeneity in isolation, either assuming a shared label space while modeling domain shift, or assuming a shared domain while modeling label skew. In contrast to these works, our method directly models domain-conditioned semantic structure during training, and further handles the coupled setting in which clients differ simultaneously in domain and label distribution, where the domain-specific prototypes become incomplete and the local classifiers become biased.
 
\subsection{Prototype-driven Federated Learning}

Prototype learning, which leverages the class centroids as semantic anchors, has gained traction in tasks like few-shot learning and unsupervised representation learning~\cite{zhang2021prototype,gao2024learning,ma2025protogcd}. In federated learning, this idea was introduced by FedProto~\cite{tan2022fedproto}, enabling clients to communicate lightweight prototypes instead of full models. Recently, FedGMKD~\cite{zhang2024fedgmkd} combined prototype-based knowledge distillation and discrepancy-aware aggregation to boost performance without relying on public datasets. Beyond communication efficiency, recent efforts~\cite{zhang2024fedtgp,zhou2025fedsa} have focused on improving prototype quality under data heterogeneity. Approaches have been developed to reduce prototype redundancy, and enhance semantic consistency, through techniques such as multi-level prototype clustering, adaptive contrastive margins, and sparsity-aware regularization~\cite{tan2022fedproto,tan2022federated,qiao2023mp,wang2024taming}. 
Recent studies have also explored the relationship between representation inconsistency and classifier divergence. FedFA~\cite{zhou2023fedfa} and FedSA~\cite{zhou2025fedsa} leverage feature and semantic anchors, respectively, to jointly align local representations and calibrate classifiers, but both rely on class-wise anchors without explicitly preserving domain-specific semantics.
More recently, prototype learning has also been adapted to domain shift, where methods construct intra- and inter-domain prototypes or tame cross-domain representation variance to improve generalization across domains~\cite{huang2023rethinking,wang2024taming,le2026mitigating,fu2025federated}. These works demonstrate that well-designed prototype learning can be both lightweight and robust under non-IID settings. Despite these improvements, existing prototype-driven methods aggregate prototypes without considering domain-specific differences, and our conference version~\cite{Le_2026_CVPR} addresses this by explicitly constructing domain-specific prototypes to preserve intra-domain semantics. Nevertheless, the construction of a complete domain-specific prototype tensor requires every class to be observed by at least one client in each domain. Under joint domain and label heterogeneity, this assumption no longer holds: some class-domain prototypes are supported by few samples or are never observed at all. In this work, we study how the domain-specific prototypes degrade in this regime and propose to reconstruct and refine them, rather than treating each prototype as a directly available estimate.
Furthermore, unlike existing anchor-based classifier calibration methods, we leverage refined domain-specific prototypes to calibrate classifier weights while adaptively emphasizing locally under-represented classes.

  \begin{figure*}[t]
	\centering
	\includegraphics[width=0.95\linewidth]{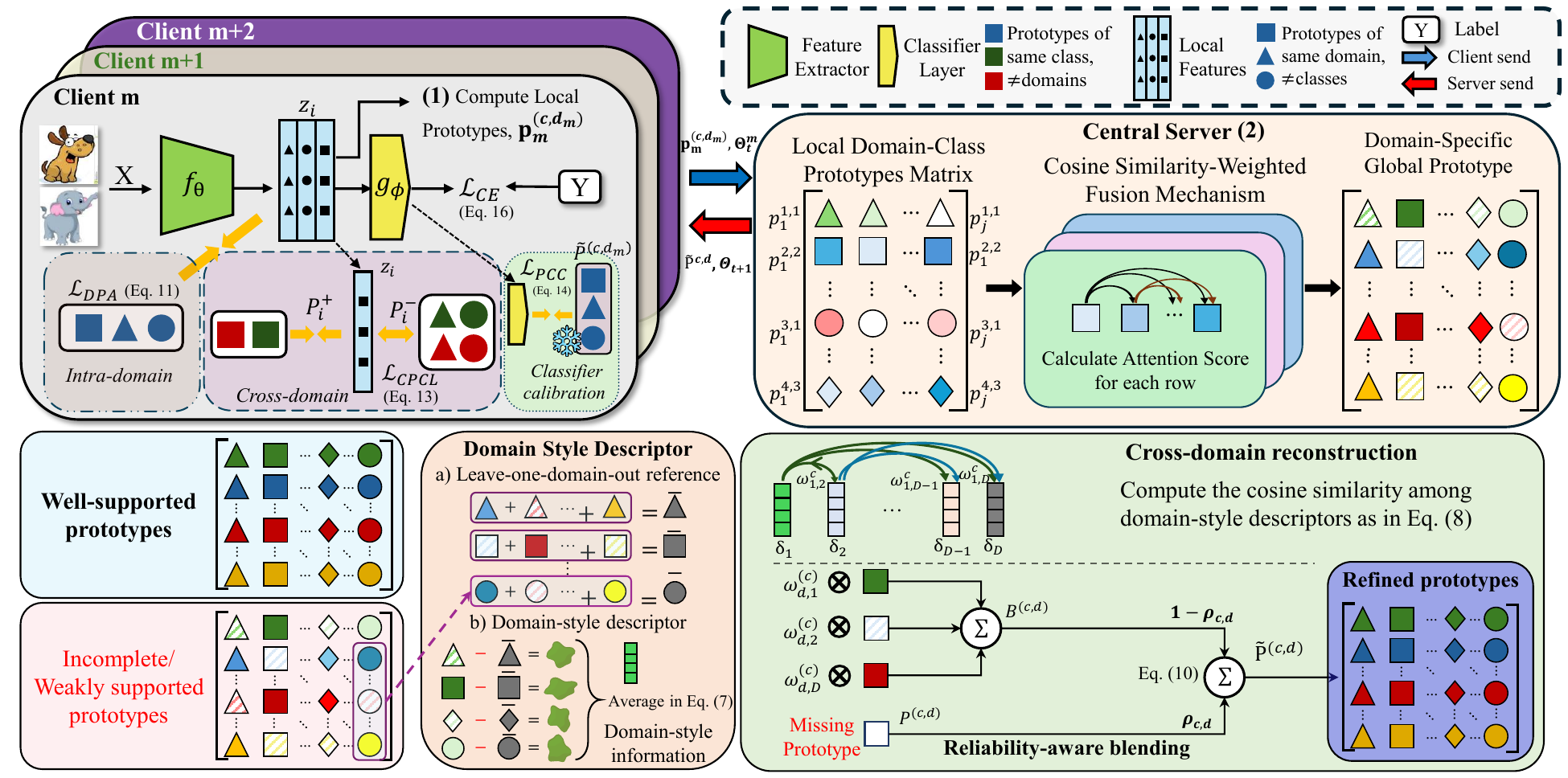}
\caption{Overview of FedDAP+. Clients compute local class prototypes and train with domain-consistent prototype alignment (DPA), cross-domain prototype contrastive learning (CPCL), and prototype-guided classifier calibration (PCC). The server constructs domain-specific global prototypes through cosine similarity-weighted aggregation. It then estimates class-content-reduced domain-style descriptors, reconstructs missing or weakly supported class--domain prototypes from similar domains, and applies reliability-aware blending. The resulting refined prototypes guide subsequent local training.}
\label{fig:system} 
\end{figure*}

\section{Methodology}
\label{sec:method}
 Fig.~\ref{fig:system} illustrates the overall framework of FedDAP+, in which the server constructs and refines domain-specific prototypes, and the clients use these prototypes for feature alignment and classifier calibration.
% --- Section-reference macro: renders as "§<number>". Move to the preamble if preferred. ---
\providecommand{\secref}[1]{\S\ref{#1}}
 
\subsection{Preliminaries}
\label{subsec:pre}
 
We consider a standard FL setup involving a central server and $M$ clients. Each client $m \in \{1, \dots, M\}$ possesses a private local dataset $\mathcal{D}_m = \{(x_i^m, y_i^m)\}_{i=1}^{n_m}$, where $x_i^m \in \mathcal{X}$ denotes data samples and $y_i^m \in \mathcal{Y} = \{1,\dots,C\}$ represents the corresponding labels. All clients share a global label space but differ in both domain and label distribution. Each client belongs to a single domain $d_m \in \{1, \dots, D\}$, where the class-conditional distribution $P(x\mid y)$ varies across domains (\textit{domain shift}). Meanwhile, the label distribution $P(y)$ varies across clients (\textit{label heterogeneity}), potentially leading to incomplete local class coverage. Each client model comprises a shared architecture $\Theta=\{\theta,\phi\}$, consisting of a \textit{feature extractor} $f_\theta: \mathcal{X} \rightarrow \mathbb{R}^I$ and a \textit{classifier} $g_\phi: \mathbb{R}^I \rightarrow \mathbb{R}^C$, where $\phi_c \in \mathbb{R}^I$ denotes the classifier weight vector of class $c$.
 
Clients train locally on their private data and periodically communicate model updates and prototypes to the server. The global objective minimizes the weighted sum of local empirical risks:
\begin{equation}
\min_{\Theta} \sum_{m=1}^{M} \frac{n_m}{n} \cdot \mathcal{L}_m(\Theta),
\end{equation}
where $n_m = |\mathcal{D}_m|$, $n = \sum_{m=1}^{M} n_m$, and the local objective on client $m$ is defined as:
\begin{equation}
\mathcal{L}_m(\Theta) = \frac{1}{n_m} \sum_{(x_i^m, y_i^m) \in \mathcal{D}_m} \mathcal{L}\big(g_\phi(f_\theta(x_i^m)), y_i^m\big),
\end{equation}
with $\mathcal{L}(\cdot, \cdot)$ denoting a task-specific loss function. To characterize the label heterogeneity, we denote by $n_{c,d}$ the total number of class-$c$ samples over all clients in domain $d$, and define the set of \textit{observed} class-domain pairs $\mathcal{O}=\{(c,d)\mid n_{c,d}>0\}$. Some class-domain pairs $(c,d)\notin\mathcal{O}$ are not observed by any client, while others have small $n_{c,d}$ and are supported by only a few samples.
 
\subsection{Domain-Specific Prototypes}
\label{subsec:proto}
 
\noindent\textbf{Motivation.} In prototype-based federated learning, global prototypes are typically constructed by averaging local class prototypes across all clients, implicitly assuming class semantics are consistent across domains. However, samples of the same class may have different feature representations across domains due to variations in visual style, modality, or environment. Averaging these diverse representations into a single prototype may weaken domain-specific semantics, leading to \textit{semantic dilution}. To address this issue, we construct \textbf{domain-specific global prototypes}, maintaining a unique and separate prototype for each \textit{class–domain pair} instead of a single prototype per class. We first review the construction of these prototypes and then introduce reliability-aware prototype refinement to handle missing and weakly supported prototype.
 
\subsubsection{Local Prototype Computation}
\label{subsubsec:local}
For each locally observed class $c$ with $|\mathcal{D}_m^{(c)}|>0$, client $m$ with domain identifier $d_m$ computes a local prototype $\mathbf{p}_m^{(c, d_m)} \in \mathbb{R}^I$ by averaging the feature embeddings extracted by the shared encoder from its class-$c$ samples:
\begin{align}
\begin{split}
    \mathbf{p}_m^{(c, d_m)} &= \frac{1}{|\mathcal{D}_m^{(c)}|} \sum_{(x_i^m, y_i^m) \in \mathcal{D}_m^{(c)}} f_\theta(x_i^m),
    \\
    \mathbf{p}_m&=[\mathbf{p}_m^{(1,d_m)},\mathbf{p}_m^{(2,d_m)},\dots,\mathbf{p}_m^{(C,d_m)}] \in \mathbb{R}^{C \times I},
\label{eq:local_proto}
\end{split}
\end{align}
where $\mathcal{D}_m^{(c)} \subset \mathcal{D}_m$ denotes the subset of client $m$'s data belonging to class $c$. For classes absent from the local dataset, the corresponding prototype entries are marked as missing and excluded from aggregation. Each client sends its local prototypes $\mathbf{p}_m$, domain identifier $d_m$, and per-class sample counts $\{n_c^{(m)}\}_{c=1}^{C}$ to the server. The server then obtains the total number of samples of class $c$ in domain $d$ as $n_{c,d}=\sum_{m:\,d_m=d}n_c^{(m)}$.
 
\subsubsection{Domain-Specific Global Prototype Aggregation}
\label{subsubsec:agg}
For each class $c$ and domain $d$, the server collects all prototypes from clients associated with domain $d$, forming a set $\{\mathbf{p}_j^{(c,d)}\}_{j=1}^{N_{c,d}}$, where $N_{c,d}$ is the number of client prototypes available for that $(c,d)$ pair. We construct the domain-specific global prototype using a cosine similarity-weighted fusion mechanism, assigning higher weights to prototypes that are more semantically consistent with others in the same domain. The attention weight $\alpha_j$ for each local prototype is computed as:
\begin{equation}
    S_j = \sum_{k \neq j} \cos(\mathbf{p}_j^{(c,d)}, \mathbf{p}_k^{(c,d)}), \quad
    \alpha_j = \frac{\exp(S_j / \tau_{agg})}{\sum_{l=1}^{N_{c,d}} \exp(S_l / \tau_{agg})},
\label{eq:attention}
\end{equation}
where $S_j$  measures the consistency of the $j$-th local prototype with other prototypes of the same class and domain, and $\tau_{agg}$ is a temperature parameter that controls the sharpness of aggregation weights. The domain-specific prototype is then aggregated as:
\begin{equation}
\begin{aligned}
\mathbf{P}^{(c,d)} &= \sum_{j=1}^{N_{c,d}} \alpha_j \cdot \mathbf{p}_j^{(c,d)},\\
\mathbf{P} &= 
\begin{bmatrix}
\mathbf{P}^{(1,1)} & \mathbf{P}^{(2,1)} & \cdots & \mathbf{P}^{(C,1)} \\
\mathbf{P}^{(1,2)} & \mathbf{P}^{(2,2)} & \cdots & \mathbf{P}^{(C,2)} \\
\vdots             & \vdots             & \ddots & \vdots \\
\mathbf{P}^{(1,D)} & \mathbf{P}^{(2,D)} & \cdots & \mathbf{P}^{(C,D)} 
\end{bmatrix}  \in \mathbb{R}^{D \times C \times I},
\end{aligned}
\label{eq:domain_proto_agg}
\end{equation}
where $\mathbf{P}^{(c,d)}$ is the domain-specific global prototype of class $c$ in domain $d$. The resulting prototype tensor $\mathbf{P}$ is organized such that each row corresponds to a domain and each column corresponds to a class. With complete class coverage in each domain, all entries of $\mathbf{P}$ are available. However, under label heterogeneity, an entry $\mathbf{P}^{(c,d)}$ with $(c,d)\notin\mathcal{O}$ is \textit{missing} because no client in domain $d$ has samples of class $c$. Moreover, a prototype constructed from only a few class-$c$ samples (small $n_{c,d}$) may be unreliably estimated. As a result, the prototype tensor that becomes incomplete and unreliable, motivating the reliability-aware prototype refinement introduced in the following subsection.
 
\subsubsection{Reliability-Aware Prototype Refinement}
\label{subsubsec:refine}
To recover missing class--domain prototypes and refine weakly supported ones, we construct a cross-domain estimate from same-class prototypes in other domains and combine it with an available observation according to its reliability.  
Specifically, the refinement consists of three stages. First, we estimate a domain-style descriptor $\boldsymbol{\delta}_d$ to capture domain-specific characteristics while reducing the influence of class semantics. Second, we use these descriptors to reconstruct each target prototype $\mathbf{B}^{(c,d)}$ by combining same-class prototypes from other domains according to their similarity to the target domain. Finally, we obtain the refined prototype $\tilde{\mathbf{P}}^{(c,d)}$ by combining the reconstructed and observed prototypes according to the reliability of $\mathbf{P}^{(c,d)}$, or directly using the reconstructed prototype  when the observed prototype is missing.

\noindent\textbf{Domain-style descriptor.}
To transfer same-class information across domains, we first estimate the domain-dependent deviation while reducing the influence of class content. For class $c'$ and target domain $d$, we compute a leave-one-domain-out reference by averaging the corresponding class prototypes from other domains:
\begin{equation}
\mathbf{u}_{c'}^{(-d)}
=
\frac{1}{|\mathcal{S}_{c'}\setminus\{d\}|}
\sum_{d'\in\mathcal{S}_{c'}\setminus\{d\}}
\mathbf{P}^{(c',d')},
\label{eq:uref}
\end{equation}
where $\mathcal{S}_{c'}=\{d'\mid(c',d')\in\mathcal{O}\}$ denotes the set of domains in which class $c'$ is observed. By subtracting this reference from the corresponding prototype in domain $d$, we reduce the influence of class-specific semantics and capture the domain-specific deviation. We then construct the domain-style descriptor by averaging these deviations across classes:
\begin{equation}
\begin{aligned}
\boldsymbol{\delta}_d
&=
\frac{1}{|\mathcal{A}_d^{\ast}|}
\sum_{c'\in\mathcal{A}_d^{\ast}}
\left(
\mathbf{P}^{(c',d)}-\mathbf{u}_{c'}^{(-d)}
\right),\\
\mathcal{A}_d^{\ast}
&=
\left\{
c'\in\mathcal{A}_d
\;\middle|\;
|\mathcal{S}_{c'}\setminus\{d\}|\geq 1
\right\},
\end{aligned}
\label{eq:delta}
\end{equation}
where $\mathcal{A}_d$ is the set of classes observed in domain $d$. The descriptor is defined only when $\mathcal{A}_d^{\ast}$ is nonempty. The leave-one-domain-out construction in Eq.~\eqref{eq:uref} prevents the target domain from contributing to its own reference.
 
\noindent\textbf{Cross-domain reconstruction.}
For each target class-domain pair $(c,d)$, we reconstruct its prototype using same-class prototypes from other domains. To account for domain differences, we assign higher weights to domains that are more similar to the target domain based on their domain-style descriptors. Let $\mathcal{V}_{c,d}$ denote the domains in $\mathcal{S}_c\setminus\{d\}$ with valid nonzero descriptors. For a target with a valid nonzero descriptor and $\mathcal{V}_{c,d}\ne\varnothing$, we compute the reconstruction weights and the reconstructed prototype as follows:
{
\begin{equation}
\begin{aligned}
\omega_{d,d'}^{(c)}
&=
\frac{
\exp\!\left(
\cos(\boldsymbol{\delta}_d,\boldsymbol{\delta}_{d'})
/\tau_{ref}
\right)
}{
\displaystyle
\sum_{d''\in\mathcal{V}_{c,d}}
\exp\!\left(
\cos(\boldsymbol{\delta}_d,\boldsymbol{\delta}_{d''})
/\tau_{ref}
\right)
}, \\
\mathbf{B}^{(c,d)}
&=
\sum_{d'\in\mathcal{V}_{c,d}}
\omega_{d,d'}^{(c)}\,\mathbf{P}^{(c,d')},
\end{aligned}
\label{eq:recon}
\end{equation}
}

\noindent where $\mathcal{S}_c=\{d'\mid(c,d')\in\mathcal{O}\}$ denotes the set of domains in which class $c$ is observed and $\tau_{ref}$ is a temperature. The reconstructed prototype $\mathbf{B}^{(c,d)}$ incorporates more class-specific information from domains with similar characteristics. The target domain is excluded from the donor set, preventing the potentially unreliable observation $\mathbf{P}^{(c,d)}$ from directly contributing to its cross-domain reconstruction.
 \begin{algorithm}[t]
    \caption{\textbf{FedDAP+}}
    \label{alg:feddapplus}
    \raggedright
    \textbf{Input}: Communication rounds $R$, local epochs $E$, number of clients $M$, local datasets $\{\mathcal{D}_m\}_{m=1}^{M}$, loss weights $\lambda_1,\lambda_2,\lambda_3$.\\
    \textbf{Output}: Global model $\Theta_R$
    \begin{algorithmic}[1]
    \STATE \textbf{Server Execution:}
    \STATE Initialize global model $\Theta_0$ and empty $\tilde{\mathbf{P}}$
    \FOR{$t=0,\dots,R-1$}
    \FOR{each client $m=1,\dots,M$ \textbf{in parallel}}
    \STATE $\Theta_t^m,\ \mathbf{p}_m,\ \{n_c^{(m)}\}_{c=1}^{C} \leftarrow \textbf{LocalUpdate}(m,\Theta_t,\tilde{\mathbf{P}})$
    \ENDFOR
    \STATE Aggregate domain-specific global prototypes $\mathbf{P}$ (Eqs.~\ref{eq:attention}--\ref{eq:domain_proto_agg})
    \STATE $n_{c,d}\leftarrow\sum_{m:\,d_m=d} n_c^{(m)}$ for all $(c,d)$
    \STATE /* Reliability-aware prototype refinement */
    \STATE $\tilde{\mathbf{P}} \leftarrow \textbf{Refine}(\mathbf{P},\{n_{c,d}\})$ \quad (\secref{subsubsec:refine}, Alg.~\ref{alg:refine})
    \STATE /* Global model update */
    \STATE $\Theta_{t+1}\leftarrow\sum_{m=1}^{M}\frac{n_m}{n}\,\Theta_t^m$
    \ENDFOR
    \STATE \textbf{Client Execution:}
    \STATE \textbf{LocalUpdate}($m,\Theta_t,\tilde{\mathbf{P}}$):
    \STATE $\{\theta,\phi\}\leftarrow\Theta_t$
    \STATE /* Rarity weights from local label counts */
    \STATE $n_c^{(m)}\leftarrow|\mathcal{D}_m^{(c)}|$ for all $c$
    \STATE $r_c\leftarrow n_c^{(m)}/\max_{c'}n_{c'}^{(m)}$, \ $\beta_c\leftarrow(1-r_c)^2$ for all $c$ \quad (Eq.~\ref{eq:beta})
    \FOR{$e=1,\dots,E$}
    \FOR{each batch $\mathcal{B}\subset\mathcal{D}_m$}
    \STATE $z_i\leftarrow f_\theta(x_i^m)$, \ $s_i\leftarrow g_\phi(z_i)$ \ for $(x_i^m,y_i^m)\in\mathcal{B}$
   \STATE Compute $\mathcal{L}_{\mathrm{CE}}$ from logits and labels, and $\mathcal{L}_{\mathrm{DPA}}$, $\mathcal{L}_{\mathrm{CPCL}}$ using available prototypes in $\tilde{\mathbf{P}}$ (Eqs.~\ref{eq:ce}, \ref{eq:dpa}, \ref{eq:cpcl})
    \STATE Compute $\mathcal{L}_{\mathrm{PCC}}$ with available fixed anchors and $\{\beta_c\}$ (Eq.~\ref{eq:calib})
    \STATE $\mathcal{L}\leftarrow\mathcal{L}_{\mathrm{CE}}+\lambda_1\mathcal{L}_{\mathrm{DPA}}+\lambda_2\mathcal{L}_{\mathrm{CPCL}}+\lambda_3\mathcal{L}_{\mathrm{PCC}}$ \quad (Eq.~\ref{eq:total})
    \STATE Update $\{\theta,\phi\}$ by gradient descent on $\mathcal{L}$ \quad /* $\nabla_\theta\mathcal{L}_{\mathrm{PCC}}=0$: PCC updates $\phi$ only */
    \ENDFOR
    \ENDFOR
    \STATE Compute $\mathbf{p}_m^{(c,d_m)}$ for each locally observed class $c$ \quad (Eq.~\ref{eq:local_proto})
    \STATE \textbf{return} $\Theta_t^m\leftarrow\{\theta,\phi\}$, $\mathbf{p}_m$, $\{n_c^{(m)}\}_{c=1}^{C}$
    \end{algorithmic}
\end{algorithm}

\begin{algorithm}[t]
    \caption{\textbf{Reliability-Aware Prototype Refinement}}
    \label{alg:refine}
    \raggedright
    \textbf{Input}: Observed prototypes $\{\mathbf{P}^{(c,d)}\!\mid\!(c,d)\in\mathcal{O}\}$, sample counts $\{n_{c,d}\}$, class-observing domain sets $\{\mathcal{S}_c\}$, domain-observed class sets $\{\mathcal{A}_d\}$, temperature $\tau_{ref}$.\\
    \textbf{Output}: Refined prototype tensor $\tilde{\mathbf{P}}$
    \begin{algorithmic}[1]
    \STATE \textbf{Refine}($\mathbf{P},\{n_{c,d}\}$):
    \STATE /* Domain-style descriptors */
    \FOR{each domain $d=1,\dots,D$}
     \STATE Construct $\mathcal{A}_d^{\ast}$ according to Eq.~\eqref{eq:delta}
    \FOR{each class $a\in\mathcal{A}_d^{\ast}$}
    \STATE $\mathbf{u}_a^{(-d)} \leftarrow$ leave-$d$-out content reference (Eq.~\ref{eq:uref})
    \ENDFOR
    \IF{$\mathcal{A}_d^{\ast}\ne\varnothing$}
    \STATE $\boldsymbol{\delta}_d \leftarrow \frac{1}{|\mathcal{A}_d^{\ast}|}\sum_{a\in\mathcal{A}_d^{\ast}}\big(\mathbf{P}^{(a,d)}-\mathbf{u}_a^{(-d)}\big)$ \quad (Eq.~\ref{eq:delta})
    \ENDIF
    \ENDFOR
    \STATE /* Cross-domain reconstruction and reliability-aware blending */
    \FOR{each pair $(c,d)$, $c=1,\dots,C$, $d=1,\dots,D$}
    \STATE Construct $\mathcal{V}_{c,d}$ from valid donor descriptors
    \IF{$\boldsymbol{\delta}_d$ is defined and nonzero and $\mathcal{V}_{c,d}\ne\varnothing$}
    \STATE $\omega_{d,d'}^{(c)}\leftarrow \mathrm{softmax}_{d'\in\mathcal{V}_{c,d}}\!\big(\cos(\boldsymbol{\delta}_d,\boldsymbol{\delta}_{d'})/\tau_{ref}\big)$
    \STATE $\mathbf{B}^{(c,d)}\leftarrow \sum_{d'\in\mathcal{V}_{c,d}}\omega_{d,d'}^{(c)}\,\mathbf{P}^{(c,d')}$ \quad (Eq.~\ref{eq:recon})
    \IF{$(c,d)\in\mathcal{O}$}
    \STATE $\rho_{c,d}\leftarrow n_{c,d}/\max_{d'}n_{c,d'}$ \quad (Eq.~\ref{eq:rho})
    \STATE $\tilde{\mathbf{P}}^{(c,d)}\leftarrow \rho_{c,d}\,\mathbf{P}^{(c,d)}+(1-\rho_{c,d})\,\mathbf{B}^{(c,d)}$
    \ELSE
    \STATE $\tilde{\mathbf{P}}^{(c,d)}\leftarrow \mathbf{B}^{(c,d)}$
    \ENDIF
    \ELSIF{$(c,d)\in\mathcal{O}$}
    \STATE $\tilde{\mathbf{P}}^{(c,d)}\leftarrow \mathbf{P}^{(c,d)}$ \quad /* no valid donor: keep observation */
    \ELSE
    \STATE leave $(c,d)$ unfilled
    \ENDIF
    \ENDFOR
    \STATE \textbf{return} $\tilde{\mathbf{P}}$ \quad (Eq.~\ref{eq:refine})
    \end{algorithmic}
\end{algorithm}
\noindent\textbf{Reliability-aware blending.}
To determine how much information should be transferred from other domains, we estimate the reliability of prototype based on its sample support. Specifically, we compare the number of class-$c$ samples in domain $d$ with the largest number of samples of the same class across all domains:
\begin{equation}
\rho_{c,d} = \frac{n_{c,d}}{\max_{d'} n_{c,d'}}\in[0,1].
\label{eq:rho}
\end{equation}
The reliability coefficient $\rho_{c,d}$ is defined for classes observed in at least one domain. When a valid cross-domain reconstruction exists, we obtain the refined prototype by combining the observed and reconstructed prototypes according to this coefficient:
\begin{equation}
\tilde{\mathbf{P}}^{(c,d)} =
\begin{cases}
\rho_{c,d}\,\mathbf{P}^{(c,d)} + (1-\rho_{c,d})\,\mathbf{B}^{(c,d)}, & (c,d)\in\mathcal{O},\\[4pt]
\mathbf{B}^{(c,d)}, & (c,d)\notin\mathcal{O}.
\end{cases}
\label{eq:refine}
\end{equation}
Accordingly, a prototype with high relative sample support is largely preserved, whereas a weakly supported prototype relies more heavily on the cross-domain reconstruction. If the prototype is missing, the reconstruction is used directly. When $\mathbf{B}^{(c,d)}$ cannot be formed because the target descriptor is invalid or no valid donor observes class $c$, we retain the observed prototype if available and otherwise leave the pair unfilled. The resulting tensor $\tilde{\mathbf{P}}$ is then used to guide local training. Unavailable entries are excluded from prototype-based objectives. If no valid target is available for an objective, its contribution is set to zero.
 
\subsection{Prototype-Guided Local Training}
\label{subsec:local}
 
Existing domain-agnostic alignment forces every client to align local features with global prototypes, overlooking the distinct feature distributions that arise under domain shift. To overcome this limitation, we leverage the refined domain-specific prototypes by segmenting them into two groups according to the client domain: intra-domain and cross-domain prototypes.  Beyond this dual alignment inherited from FedDAP, we further introduce a prototype-guided classifier calibration that corrects the classifier bias caused by label heterogeneity.
 
\subsubsection{Domain-Consistent Prototype Alignment}
\label{subsubsec:dpa}
Aligning local features to general global prototypes without considering domain-specific characteristics can lead to semantic inconsistency. To mitigate this, we design a domain-consistent alignment that leverages the \textit{intra-domain prototypes}, those corresponding to the client's own domain. For a sample $(x_i^m, y_i^m)$ from client $m$ with domain identifier $d_m$, we extract the feature vector $z_i = f_\theta(x_i^m) \in \mathbb{R}^I$ and align it with the corresponding refined domain-specific prototype $\tilde{\mathbf{P}}^{(y_i^m,d_m)}$. The Domain-Consistent Prototype Alignment (DPA) loss is defined as:
\begin{equation}
\mathcal{L}_{\mathrm{DPA}} = \frac{1}{|\mathcal{B}|}\sum_{i\in\mathcal{B}} \left(1-\cos\left(z_i,\tilde{\mathbf{P}}^{(y_i^m,d_m)}\right)\right),
\label{eq:dpa}
\end{equation}
where $\mathcal{B}$ denotes the local mini-batch. Samples without an available intra-domain anchor contribute zero to this loss. Cosine similarity emphasizes angular alignment between features and prototypes, making the loss robust to scale variations across domains. This encourages each local feature to align with its class-specific, domain-relevant prototype, promoting semantic consistency and stabilizing training under domain shift.

\subsubsection{Cross-Domain Prototype Contrastive Learning}
\label{subsubsec:cpcl}
While intra-domain alignment preserves domain-specific semantics, relying solely on intra-domain prototypes may limit generalization across domains. To overcome this, we use contrastive learning to pull local features toward same-class prototypes from other domains and push them away from different classes. This allows the model to learn common class semantics across different domains, thereby encouraging domain-invariant feature representations. Given a local feature $z_i = f_\theta(x_i^m)$ on client $m$ (domain $d_m$), we define its cross-domain positive and negative prototype sets over the refined prototypes as:
\begin{equation}
\begin{aligned}
\mathcal{P}_i^+ &= \bigl\{\,\tilde{\mathbf{P}}^{(y_i^m, d')}\;\big|\;d'\neq d_m\bigr\}, \\[4pt]
\mathcal{P}_i^- &= \bigl\{\,\tilde{\mathbf{P}}^{(c', d')}\;\big|\;c'\neq y_i^m,\;d'\neq d_m\bigr\}.
\end{aligned}
\label{eq:cpcl_sets}
\end{equation}
We then enforce each local feature to be similar to the positive cross-domain prototypes and dissimilar to the negative ones. The Cross-Domain Prototype Contrastive Learning (CPCL) loss is defined as:
\begin{equation}
\mathcal{L}_{\mathrm{CPCL}}
= -\frac{1}{|\mathcal{B}|}\sum_{i\in\mathcal{B}}
\log
\frac{
  \displaystyle\sum_{p\in\mathcal{P}_i^+}\exp\!\bigl(\cos(z_i,p)/\tau_{cross}\bigr)
}{
  \displaystyle\sum_{p\in\mathcal{P}_i^+\cup\mathcal{P}_i^-}\exp\!\bigl(\cos(z_i,p)/\tau_{cross}\bigr)
},
\label{eq:cpcl}
\end{equation}
where $\tau_{cross}$ is a temperature and $\mathcal{B}$ is the local mini-batch. Both prototype sets contain only available entries, and samples with no valid positive prototype contribute zero to the contrastive loss.  By aligning local features with positive cross-domain prototypes, CPCL encourages semantic consistency across domains, while contrasting them with negative prototypes improves class discrimination. Moreover, using the refined prototype tensor $\tilde{\mathbf{P}}$ provides additional cross-domain alignment targets for class-domain pairs that are missing from the original prototype tensor.

\subsubsection{Prototype-Guided Classifier Calibration}
\label{subsubsec:calib}
While DPA and CPCL primarily guide feature representation learning, they do not explicitly address classifier bias caused by label heterogeneity. In particular, classes with abundant local samples receive stronger supervision, whereas rare or absent classes provide limited guidance for classifier optimization. As a result, local classifiers tend to favor locally dominant classes, which may distort the decision boundaries of the global model after aggregation. To alleviate this issue, we leverage the refined domain-specific prototypes as semantic anchors to calibrate the classifier weights. Specifically, let $\phi_c \in \mathbb{R}^I$ denote the weight vector associated with class $c$ in the classifier $g_\phi$. Rather than treating prototypes as synthetic training samples, we directly regularize the classifier weights toward their corresponding anchors. The Prototype-Guided Classifier Calibration (PCC) loss is defined as:
\begin{equation}
{
\begin{aligned}
\mathcal{L}_{\mathrm{PCC}} &= -\frac{1}{\sum_{c\in\mathcal{K}_m}\beta_c}
\sum_{c\in\mathcal{K}_m}\beta_c \\
&\quad\cdot\log\frac{\exp\!\big(\phi_c^{\top}\tilde{\mathbf{P}}^{(c,d_m)}/\tau_{pcc}\big)}
{\sum_{c'\in\mathcal{K}_m}\exp\!\big(\phi_c^{\top}\tilde{\mathbf{P}}^{(c',d_m)}/\tau_{pcc}\big)},
\end{aligned}}
\label{eq:calib}
\end{equation}
\noindent where $\mathcal{K}_m$ denotes the set of classes with available refined prototypes in domain $d_m$, $\phi_c$ is the classifier weight vector associated with class $c$, and $\tau_{\mathrm{pcc}}$ is a temperature parameter. Equation~\eqref{eq:calib} encourages each classifier weight vector to align with its corresponding domain-specific semantic anchor while reducing its similarity to the anchors of other classes.

\noindent\textbf{Rarity weighting.} Since well-represented classes already receive sufficient supervision through the cross-entropy loss, further calibrating these classes may be unnecessary or interfere with $\mathcal{L}_{\mathrm{CE}}$. Therefore, we assign higher calibration weights to classes with fewer local samples. Specifically, let $r_c = n_c^{(m)}/\max_{c'} n_{c'}^{(m)}$ denote the relative sample proportion of class $c$, where $n_c^{(m)}$ is the number of class-$c$ samples on client $m$. The calibration weight is defined as:
\begin{equation}
\beta_c = (1-r_c)^{2}.
\label{eq:beta}
\end{equation}
The locally dominant class ($r_c=1$) receives zero weight, locally absent classes ($r_c=0$) receive the largest weight when their anchors are available. The squared form concentrates the calibration on the under-represented classes that the classifier cannot learn from local data alone. If $\sum_{c\in\mathcal{K}_m}\beta_c=0$, we set $\mathcal{L}_{\mathrm{PCC}}=0$.

\noindent\textbf{Classifier-only update.} The refined prototypes $\tilde{\mathbf{P}}^{(c,d_m)}$ are fixed when optimizing $\mathcal{L}_{\mathrm{PCC}}$. Therefore, the calibration loss updates only the classifier parameters $\phi$ without affecting the feature extractor parameters $\theta$. The representation is therefore learned from real local samples and the prototype-alignment objectives, while prototype-based calibration is restricted to the classifier.

\subsubsection{Overall Objective}
\label{subsubsec:overall}
Following FedDAP, we also apply the cross-entropy loss on the logits $s_i=g_\phi(z_i)$ for classification:
\begin{equation}
\mathcal{L}_{\mathrm{CE}} = -\mathbf{1}_{y_i} \log \left( \sigma(s_i) \right),
\label{eq:ce}
\end{equation}
where $\sigma$ denotes softmax function. The overall local objective of FedDAP+ is defined as:
\begin{equation}
\mathcal{L} = \mathcal{L}_{\mathrm{CE}} + \lambda_1\mathcal{L}_{\mathrm{DPA}} + \lambda_2\mathcal{L}_{\mathrm{CPCL}} + \lambda_3\mathcal{L}_{\mathrm{PCC}},
\label{eq:total}
\end{equation}
where $\lambda_1$, $\lambda_2$, and $\lambda_3$ control the contributions of the corresponding loss terms. The two proposed components are coupled, as the classifier calibration in Eq.~\eqref{eq:calib} uses the refined prototypes from Eq.~\eqref{eq:refine} as semantic anchors. The overall procedure is summarized in Algorithm~\ref{alg:feddapplus}.

% =============================================================
%  Algorithms.  Requires: \usepackage{algorithm}, \usepackage{algorithmic},
%  \usepackage{xcolor} with \definecolor{steelblue}{RGB}{70,130,180}.
% =============================================================

\section{Experiments}
\label{sec:experiments}

\subsection{Experimental Setup}
\label{subsec:experimental_setup}
\begin{table*}[t]
\centering
\caption{Top-1 accuracy (\%) on each domain and the average (Avg) over domains under label heterogeneity $\alpha\in\{0.1,0.3,0.5\}$. Best and second-best results in each block are in \textbf{bold} and \underline{underlined}.}
\label{tab:main}
\small
\setlength{\tabcolsep}{2.4pt}
\renewcommand{\arraystretch}{1.08}
\resizebox{\textwidth}{!}{%
\begin{tabular}{c|l|cccccc|cccccc|cccccccc}
\toprule
\multirow{2}{*}{$\alpha$} & \multirow{2}{*}{Method} & \multicolumn{6}{c|}{Office-10} & \multicolumn{6}{c|}{PACS} & \multicolumn{8}{c}{DomainNet} \\
 &  & Caltech & Amazon & Webcam & DSLR & \textbf{Avg} & $\Delta$ & Photo & Art & Cartoon & Sketch & \textbf{Avg} & $\Delta$ & Clipart & Infograph & Painting & Quickdraw & Real & Sketch & \textbf{Avg} & $\Delta$ \\
\midrule
\multirow{13}{*}{\rotatebox{90}{$\alpha=0.1$}} & FedAvg & 48.57 & 48.63 & 32.76 & 26.00 & 38.99 & -- & 52.76 & 29.93 & 45.35 & 66.27 & 48.58 & -- & 61.33 & 27.35 & 43.27 & 63.28 & 53.64 & 48.66 & 49.59 & -- \\
 & FedProx & 48.84 & 47.26 & 39.31 & 36.00 & 42.85 & $+3.86$ & 59.59 & 31.34 & 46.24 & 63.73 & 50.22 & $+1.64$ & \best{63.35} & 29.79 & 45.99 & 62.12 & 55.82 & 48.59 & 50.94 & $+1.35$ \\
 & MOON & 44.02 & 45.37 & 23.45 & 17.34 & 32.54 & $-6.45$ & 52.88 & 33.58 & 44.76 & 60.46 & 47.92 & $-0.66$ & 57.90 & 29.70 & 43.72 & 53.62 & 50.16 & 41.63 & 46.12 & $-3.47$ \\
 & COPA & 49.20 & 49.05 & 32.41 & 42.00 & 43.17 & $+4.18$ & 44.93 & 23.16 & 39.02 & 53.55 & 40.17 & $-8.41$ & 58.93 & 28.11 & 44.53 & 56.28 & 53.74 & 47.50 & 48.18 & $-1.41$ \\
 & FedGA & 43.21 & 38.31 & \best{49.65} & 44.00 & 43.80 & $+4.81$ & 60.41 & 33.72 & 45.69 & 57.01 & 49.21 & $+0.63$ & 59.35 & 26.95 & 46.21 & 59.72 & 51.55 & 49.28 & 48.84 & $-0.75$ \\
 & FedProto & 50.63 & 50.42 & 36.21 & 25.33 & 40.65 & $+1.66$ & 55.19 & 31.48 & 45.26 & 68.76 & 50.17 & $+1.59$ & 61.37 & 28.72 & \best{47.09} & 59.96 & 56.48 & 48.11 & 50.29 & $+0.70$ \\
 & FPL & 47.95 & 47.16 & 31.03 & 30.67 & 39.20 & $+0.21$ & 55.37 & 29.26 & 46.41 & 70.66 & 50.42 & $+1.84$ & 59.27 & 26.80 & \second{46.50} & 53.54 & 53.16 & 45.94 & 47.54 & $-2.05$ \\
 & FedPLVM & \second{51.43} & 50.53 & \second{40.00} & 30.00 & 42.99 & $+4.00$ & 57.33 & 30.75 & 46.29 & 66.40 & 50.19 & $+1.61$ & 61.90 & 28.36 & 43.01 & \best{67.20} & 57.15 & \best{51.63} & \second{51.54} & $+1.95$ \\
 & FedRDN & 49.20 & 47.47 & \second{40.00} & \second{48.00} & \second{46.17} & $+7.18$ & 60.30 & 34.89 & 45.18 & 69.85 & 52.55 & $+3.97$ & 60.00 & 26.65 & 43.49 & 63.94 & 50.48 & 47.07 & 48.60 & $-0.99$ \\
& FedSA & 49.37 & 50.11 & 33.79 & 26.00 & 39.82 & $+0.83$ & \second{62.91} & 34.01 & \second{49.51} & 68.83 & 53.82 & $+5.24$ & 62.67 & \second{31.16} & 45.79 & 63.54 & \second{57.58} & 45.38 & 51.02 & $+1.43$ \\
 & F$^2$DC & \best{52.32} & \best{53.90} & 31.03 & 40.67 & 44.48 & $+5.49$ & 58.99 & 31.24 & 47.60 & 73.45 & 52.82 & $+4.24$ & 61.14 & 29.57 & 43.53 & 59.08 & 56.66 & \second{50.00} & 50.00 & $+0.41$ \\
 & FedDAP & 49.55 & 48.00 & 38.28 & 40.66 & 44.12 & $+5.13$ & \second{61.01} & \second{36.25} & \best{53.67} & \best{74.62} & \second{56.39} & $+7.81$ & 58.29 & 28.93 & 42.20 & 60.64 & 53.19 & 45.51 & 48.13 & $-1.46$ \\
\cline{2-22}
 & \cellcolor{blue!6}\textbf{FedDAP+} & \cellcolor{blue!6}51.42 & \cellcolor{blue!6}\second{51.62} & \cellcolor{blue!6}39.20 & \cellcolor{blue!6}\best{51.00} & \cellcolor{blue!6}\best{48.31} & \cellcolor{blue!6}$+9.32$ & \cellcolor{blue!6}\best{67.06} & \cellcolor{blue!6}\best{37.32} & \cellcolor{blue!6}\second{49.13} & \cellcolor{blue!6}\second{74.04} & \cellcolor{blue!6}\best{56.89} & \cellcolor{blue!6}$+8.31$ & \cellcolor{blue!6}\second{62.93} & \cellcolor{blue!6}\best{31.53} & \cellcolor{blue!6}44.24 & \cellcolor{blue!6}\second{64.34} & \cellcolor{blue!6}\best{58.42} & \cellcolor{blue!6}48.88 & \cellcolor{blue!6}\best{51.72} & \cellcolor{blue!6}$+2.13$ \\
\midrule
\multirow{13}{*}{\rotatebox{90}{$\alpha=0.3$}} & FedAvg & 62.95 & 69.37 & \second{61.72} & 51.33 & 61.34 & -- & 65.82 & 42.77 & 60.04 & 79.11 & 61.94 & -- & \second{65.10} & \second{36.56} & 51.94 & 72.80 & 61.18 & 52.32 & 56.65 & -- \\
 & FedProx & \second{63.84} & 68.42 & 56.90 & 50.67 & 59.96 & $-1.38$ & 66.35 & 43.55 & 56.94 & 78.30 & 61.29 & $-0.65$ & 63.24 & 33.50 & 52.01 & 71.18 & 61.20 & 53.77 & 55.82 & $-0.83$ \\
 & MOON & 56.70 & 66.74 & 42.41 & 38.00 & 50.96 & $-10.38$ & 58.57 & 45.55 & 54.73 & 78.28 & 59.28 & $-2.66$ & 60.57 & 31.71 & 47.93 & 64.84 & 57.80 & 48.15 & 51.83 & $-4.82$ \\
 & COPA & 62.50 & \best{73.16} & 57.24 & 52.00 & 61.23 & $-0.11$ & 61.48 & 37.67 & 54.69 & 72.39 & 56.56 & $-5.38$ & 61.71 & 33.96 & 51.36 & 65.42 & 60.89 & 51.59 & 54.16 & $-2.49$ \\
 & FedGA & 57.86 & 56.21 & \best{62.76} & \second{66.00} & 60.71 & $-0.63$ & 68.13 & 41.95 & 56.26 & 72.97 & 59.83 & $-2.11$ & 65.03 & 35.98 & 50.58 & 71.68 & 59.49 & 54.78 & 56.26 & $-0.39$ \\
 & FedProto & 62.50 & 71.16 & 60.69 & 55.34 & \second{62.42} & $+1.08$ & 67.65 & 43.75 & 60.93 & \best{85.51} & 64.46 & $+2.52$ & 64.04 & 36.49 & \second{53.27} & 71.58 & 60.81 & 54.64 & 56.80 & $+0.15$ \\
 & FPL & \best{64.20} & \second{71.48} & \second{61.72} & 51.33 & 62.18 & $+0.84$ & \best{69.73} & 45.89 & 58.55 & 79.26 & 63.36 & $+1.42$ & 64.42 & 33.63 & 50.97 & 70.42 & 62.02 & 51.78 & 55.54 & $-1.11$ \\
 & FedPLVM & 59.20 & 69.68 & 53.10 & 62.00 & 61.00 & $-0.34$ & 66.65 & 44.09 & 59.66 & 80.00 & 62.60 & $+0.66$ & 63.85 & 34.21 & 52.98 & 69.66 & 62.65 & 54.82 & 56.36 & $-0.29$ \\
 & FedRDN & 58.75 & 56.21 & 50.69 & 64.67 & 57.58 & $-3.76$ & 64.99 & \best{49.34} & \best{65.52} & 78.93 & 64.70 & $+2.76$ & 62.44 & \best{37.10} & 46.31 & \best{76.86} & 58.14 & 49.85 & 55.12 & $-1.53$ \\
 & FedSA & 63.04 & \second{71.90} & 54.14 & 48.67 & 59.43 & $-1.91$ & 69.26 & 43.26 & \second{61.57} & 81.42 & 63.88 & $+1.94$ & 64.19 & 35.73 & 52.46 & 70.20 & 62.19 & 54.57 & 56.56 & $-0.09$ \\
 & F$^2$DC & 62.23 & 69.26 & 50.00 & 53.33 & 58.71 & $-2.63$ & 67.89 & 43.11 & 57.75 & 84.21 & 63.24 & $+1.30$ & 62.51 & 34.18 & 50.74 & 63.50 & 61.82 & 53.04 & 54.30 & $-2.35$ \\
 & FedDAP & \best{64.20} & 69.37 & 55.17 & 53.33 & 60.52 & $-0.82$ & 68.43 & 48.71 & \second{61.40} & 82.46 & \second{65.25} & $+3.31$ & \best{66.93} & 32.41 & \second{53.27} & \second{74.12} & \second{63.40} & \best{57.83} & \second{57.99} & $+1.34$ \\
\cline{2-22}
 & \cellcolor{blue!6}\textbf{FedDAP+} & \cellcolor{blue!6}61.61 & \cellcolor{blue!6}71.05 & \cellcolor{blue!6}57.24 & \cellcolor{blue!6}\best{68.00} & \cellcolor{blue!6}\best{64.48} & \cellcolor{blue!6}$+3.14$ & \cellcolor{blue!6}\second{69.56} & \cellcolor{blue!6}\second{48.81} & \cellcolor{blue!6}61.32 & \cellcolor{blue!6}\second{84.54} & \cellcolor{blue!6}\best{66.06} & \cellcolor{blue!6}$+4.12$ & \cellcolor{blue!6}64.69 & \cellcolor{blue!6}34.79 & \cellcolor{blue!6}\best{55.63} & \cellcolor{blue!6}71.62 & \cellcolor{blue!6}\best{65.33} & \cellcolor{blue!6}\second{57.10} & \cellcolor{blue!6}\best{58.19} & \cellcolor{blue!6}$+1.54$ \\
\midrule
\multirow{13}{*}{\rotatebox{90}{$\alpha=0.5$}} & FedAvg & 62.95 & 72.95 & \second{65.17} & 48.67 & 62.43 & -- & 63.74 & 41.26 & 61.11 & 77.87 & 60.99 & -- & 64.00 & 38.96 & 51.39 & 70.86 & 60.69 & 54.56 & 56.74 & -- \\
 & FedProx & 65.36 & \best{76.84} & 58.62 & 45.33 & 61.54 & $-0.89$ & 65.22 & 42.29 & 59.96 & 79.42 & 61.72 & $+0.73$ & 64.34 & 37.99 & 51.52 & 71.06 & 61.48 & 56.92 & 57.22 & $+0.48$ \\
 & MOON & 61.16 & 73.26 & 55.52 & 36.67 & 56.65 & $-5.78$ & 62.26 & 48.81 & 64.58 & 83.88 & 64.88 & $+3.89$ & 62.29 & 36.92 & 51.94 & 67.24 & 61.58 & 51.77 & 55.29 & $-1.45$ \\
 & COPA & 62.50 & \second{76.63} & 50.34 & 44.00 & 58.37 & $-4.06$ & 63.15 & 36.01 & 52.19 & 69.31 & 55.16 & $-5.83$ & 65.68 & 36.68 & 49.96 & 64.48 & 64.28 & 51.92 & 55.50 & $-1.24$ \\
 & FedGA & 61.16 & 64.31 & \best{68.28} & 65.34 & 64.77 & $+2.34$ & \second{70.09} & 43.80 & 56.73 & 72.71 & 60.83 & $-0.16$ & 66.21 & 38.05 & 52.17 & 70.02 & 58.93 & 56.48 & 56.98 & $+0.24$ \\
 & FedProto & 64.29 & 74.42 & 59.66 & 57.33 & 63.92 & $+1.49$ & 66.11 & 45.01 & 58.73 & 78.98 & 62.21 & $+1.22$ & 64.04 & 37.01 & 50.23 & 72.40 & 61.68 & 54.20 & 56.59 & $-0.15$ \\
 & FPL & \best{68.03} & 74.42 & 59.31 & 58.67 & 65.11 & $+2.68$ & 68.43 & 40.73 & 62.55 & 79.62 & 62.83 & $+1.84$ & 66.06 & 38.63 & 52.88 & 70.90 & 63.13 & 56.52 & 58.02 & $+1.28$ \\
 & FedPLVM & \second{66.52} & 74.84 & 62.07 & 62.00 & \second{66.36} & $+3.93$ & 64.45 & 42.05 & 63.99 & 80.66 & 62.79 & $+1.80$ & 65.06 & \best{39.85} & 51.59 & 72.50 & 64.41 & 55.43 & 58.14 & $+1.40$ \\
 & FedRDN & 58.93 & 55.26 & 61.38 & \second{67.33} & 60.73 & $-1.70$ & 69.73 & \best{51.63} & \second{66.80} & 81.57 & 67.43 & $+6.44$ & 61.56 & 39.67 & 52.23 & 70.72 & 62.25 & 52.17 & 56.43 & $-0.31$ \\
 & FedSA & 63.93 & 74.42 & 61.03 & 56.00 & 63.85 & $+1.42$ & 65.76 & 45.70 & 59.20 & 80.23 & 62.72 & $+1.73$ & 65.45 & 38.78 & 52.52 & 72.18 & 63.57 & 55.76 & 58.04 & $+1.30$ \\
 & F$^2$DC & 61.96 & 76.11 & 54.83 & 55.33 & 62.06 & $-0.37$ & 64.04 & 45.01 & 57.92 & 77.74 & 61.18 & $+0.19$ & 63.66 & 39.14 & 50.81 & 68.58 & 63.64 & 51.85 & 56.28 & $-0.46$ \\
 & FedDAP & 63.12 & 76.21 & 64.14 & 53.33 & 64.20 & $+1.77$ & 67.42 & \second{51.29} & 65.44 & \best{88.07} & \second{68.05} & $+7.06$ & \second{67.13} & \second{39.73} & \second{55.44} & \best{75.12} & \second{67.73} & \second{60.87} & \second{61.00} & $+4.26$ \\
\cline{2-22}
 & \cellcolor{blue!6}\textbf{FedDAP+} & \cellcolor{blue!6}66.25 & \cellcolor{blue!6}76.00 & \cellcolor{blue!6}\best{68.28} & \cellcolor{blue!6}\best{70.00} & \cellcolor{blue!6}\best{70.13} & \cellcolor{blue!6}$+7.70$ & \cellcolor{blue!6}\best{73.29} & \cellcolor{blue!6}49.84 & \cellcolor{blue!6}\best{67.84} & \cellcolor{blue!6}\second{86.20} & \cellcolor{blue!6}\best{69.29} & \cellcolor{blue!6}$+8.30$ & \cellcolor{blue!6}\best{68.76} & \cellcolor{blue!6}39.42 & \cellcolor{blue!6}\best{58.09} & \cellcolor{blue!6}\second{74.30} & \cellcolor{blue!6}\best{68.47} & \cellcolor{blue!6}\best{60.94} & \cellcolor{blue!6}\best{61.66} & \cellcolor{blue!6}$+4.92$ \\
\bottomrule
\end{tabular}}
\end{table*}
\noindent\textbf{Datasets and data heterogeneity.}
We conduct experiments on three multi-domain image classification datasets: DomainNet~\cite{peng2019moment}, Office-10~\cite{gong2012geodesic}, and PACS~\cite{li2017deeper}. DomainNet consists of six domains, including Clipart, Infograph, Painting, Quickdraw, Real, and Sketch, from which we select 10 shared classes. Office-10 contains four domains (Caltech, Amazon, Webcam, and DSLR) covering 10 object categories, while PACS comprises four domains (Photo, Art Painting, Cartoon, and Sketch) spanning seven classes. To simulate domain heterogeneity, we construct a federated learning system with 20 clients for DomainNet and 10 clients for both Office-10 and PACS, where clients are distributed across different domains. The client-to-domain allocations are as follows: for DomainNet, Clipart (3), Infograph (1), Painting (4), Quickdraw (6), Real (4), and Sketch (2); for Office-10, Caltech (3), Amazon (2), Webcam (1), and DSLR (4); and for PACS, Photo (3), Art Painting (2), Cartoon (1), and Sketch (4). For each client, we sample data from its assigned domain according to the difficulty and size of each dataset, using sampling rates of 10\% for DomainNet, 20\% for Office-10, and 30\% for PACS.

 \begin{figure*}[t]
	\centering
	\includegraphics[width=\linewidth]{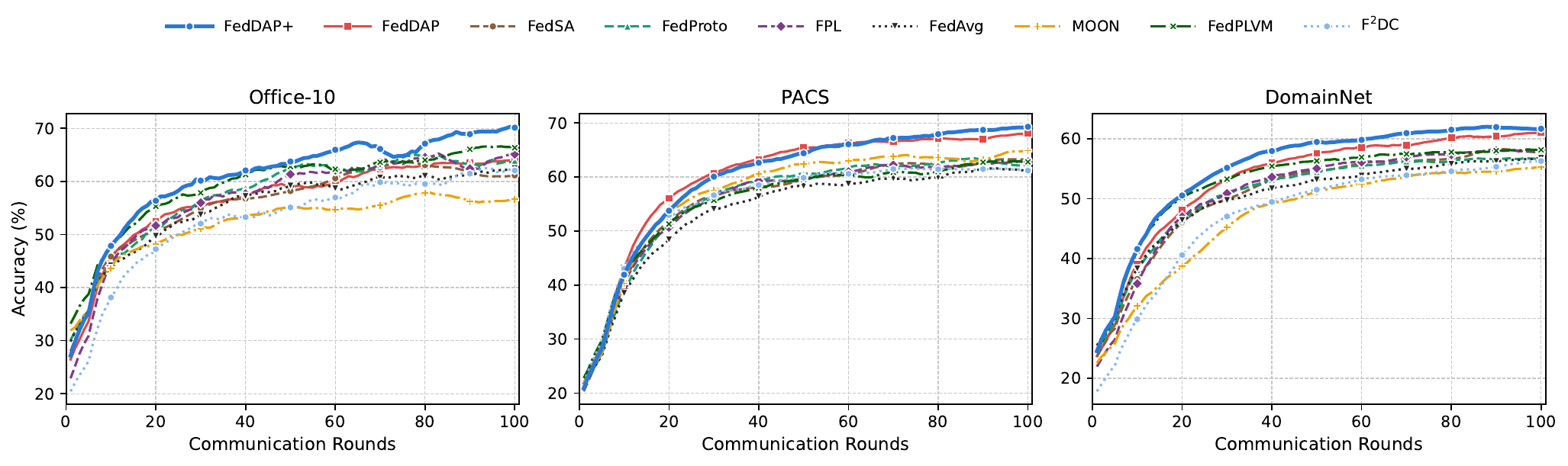}
\caption{Convergence comparison on Office-10, PACS, and DomainNet under label heterogeneity ($\alpha=0.5$). Accuracy is averaged over all domains at each communication round.}
\label{fig:convergence} 
\end{figure*}
To simulate label heterogeneity across clients, we adopt a Dirichlet distribution $\mathrm{Dir}(\alpha)$ to generate non-IID label distributions, where $\alpha \in \{0.1, 0.3, 0.5\}$ controls the degree of label imbalance. A smaller $\alpha$ induces more severe label heterogeneity, resulting in missing or under-represented classes at individual clients. Combined with the predefined client-to-domain assignments, this setting may also lead to missing or unreliable class–domain prototypes when certain classes are absent or insufficiently represented within a domain. We further consider a pure domain-shift setting without Dirichlet-based label heterogeneity to evaluate
FedDAP+ under domain heterogeneity alone.
\begin{table*}[t]
\centering
\caption{Top-1 accuracy (\%) on each domain and the average (Avg) over domains under pure domain shift. For PACS, we adopt separate training and test splits, unlike the conference version~\cite{Le_2026_CVPR}, where both training and evaluation samples were drawn from the original test split. Best and second-best results are in \textbf{bold} and \underline{underlined}.}
\label{tab:domain_skew}
\small
\setlength{\tabcolsep}{2.4pt}
\renewcommand{\arraystretch}{1.08}
\resizebox{\textwidth}{!}{%
\begin{tabular}{l|cccccc|cccccc|cccccccc}
\toprule
\multirow{2}{*}{Method} & \multicolumn{6}{c|}{Office-10} & \multicolumn{6}{c|}{PACS} & \multicolumn{8}{c}{DomainNet} \\
& Caltech & Amazon & Webcam & DSLR & \textbf{Avg} & $\Delta$ & Photo & Art & Cartoon & Sketch & \textbf{Avg} & $\Delta$ & Clipart & Infograph & Painting & Quickdraw & Real & Sketch & \textbf{Avg} & $\Delta$ \\
\midrule
FedAvg & 67.95 & 78.63 & 49.31 & 34.00 & 57.47 & -- & 67.30 & 45.69 & 70.87 & 81.47 & 66.33 & -- & 67.73 & 31.28 & 58.22 & 71.20 & 70.72 & 58.41 & 59.59 & -- \\
FedProx & 66.32 & 75.77 & 55.42 & 42.33 & 59.96 & $+2.49$ & 69.38 & 49.44 & 71.80 & 84.24 & 68.72 & $+2.39$ & 68.46 & 34.08 & 58.87 & 74.02 & 72.40 & 55.62 & 60.57 & $+0.98$ \\
MOON & 64.25 & 77.19 & 55.15 & 43.00 & 59.89 & $+2.42$ & 66.59 & 49.73 & 70.96 & 81.95 & 67.31 & $+0.98$ & 68.11 & 33.81 & 58.19 & 72.26 & 72.63 & 55.87 & 60.15 & $+0.56$ \\
COPA & 70.82 & 80.21 & 51.72 & 55.33 & 64.52 & $+7.05$ & 62.73 & 40.83 & 64.33 & 75.58 & 60.87 & $-5.46$ & 68.84 & 34.24 & 60.45 & 76.94 & 73.04 & 54.65 & 61.36 & $+1.77$ \\
FedGA & 65.27 & 76.11 & 57.24 & 51.33 & 62.49 & $+5.02$ & 71.02 & 47.68 & 65.94 & 77.87 & 65.63 & $-0.70$ & 67.20 & 33.29 & 60.81 & 74.20 & 72.34 & 58.19 & 61.00 & $+1.41$ \\
FedProto & 66.30 & 78.52 & 58.62 & 55.33 & 64.69 & $+7.22$ & 68.84 & 45.01 & 71.98 & 82.69 & 67.13 & $+0.80$ & 68.00 & 32.59 & 59.58 & 72.48 & 71.70 & 58.73 & 60.51 & $+0.92$ \\
FPL & \second{72.25} & 78.23 & 66.91 & 52.67 & 67.52 & $+10.05$ & 66.23 & 45.16 & 68.92 & 81.88 & 65.55 & $-0.78$ & 68.68 & \second{35.76} & 60.39 & 74.52 & 72.22 & 61.48 & 62.17 & $+2.58$ \\
FedPLVM & 69.39 & 80.41 & 63.95 & 61.33 & 68.77 & $+11.30$ & 66.06 & 49.10 & \best{74.18} & 84.19 & 68.38 & $+2.05$ & 69.40 & 34.15 & 60.81 & 75.37 & 73.17 & 59.85 & 62.13 & $+2.54$ \\
FedRDN & 62.95 & 73.71 & 54.83 & \best{70.67} & 65.54 & $+8.07$ & 69.73 & 48.17 & 70.91 & 85.05 & 68.47 & $+2.14$ & 65.83 & 35.31 & 56.60 & 77.94 & 74.67 & 55.69 & 61.01 & $+1.42$ \\
FedSA & 64.64 & 78.21 & 53.10 & 45.33 & 60.32 & $+2.85$ & \second{71.16} & 51.00 & 72.27 & 84.24 & 69.67 & $+3.34$ & 70.67 & \best{36.13} & 63.33 & 80.04 & 73.72 & 58.55 & 63.74 & $+4.15$ \\
F$^2$DC & 69.37 & 78.74 & 53.45 & 52.67 & 63.56 & $+6.09$ & 69.73 & 50.75 & 65.14 & 85.61 & 67.81 & $+1.48$ & 67.89 & 32.96 & 61.07 & 77.80 & 73.78 & 54.75 & 61.38 & $+1.79$ \\
FedDAP & \best{73.75} & \second{82.42} & \second{68.62} & 65.33 & \second{72.53} & $+15.06$ & 70.27 & \best{54.99} & 71.63 & \second{85.64} & \second{70.63} & $+4.30$ & \second{72.11} & 35.03 & \second{64.50} & \second{80.38} & \second{75.64} & \best{63.52} & \second{65.20} & $+5.61$ \\
\midrule
\cellcolor{black!6}\textbf{FedDAP+} & \cellcolor{black!6}72.20 & \cellcolor{black!6}\best{82.63} & \cellcolor{black!6}\best{70.69} & \cellcolor{black!6}\second{68.67} & \cellcolor{black!6}\best{73.55} & \cellcolor{black!6}$+16.08$ & \cellcolor{black!6}\best{71.22} & \cellcolor{black!6}\second{53.48} & \cellcolor{black!6}\second{73.80} & \cellcolor{black!6}\best{85.91} & \cellcolor{black!6}\best{71.10} & \cellcolor{black!6}$+4.77$ & \cellcolor{black!6}\best{73.90} & \cellcolor{black!6}34.91 & \cellcolor{black!6}\best{64.72} & \cellcolor{black!6}\best{80.80} & \cellcolor{black!6}\best{76.04} & \cellcolor{black!6}\second{62.50} & \cellcolor{black!6}\best{65.48} & \cellcolor{black!6}$+5.89$ \\
\bottomrule
\end{tabular}}
\end{table*}

\begin{table*}[t]
\centering
\caption{Top-1 accuracy (\%) on unseen domains under domain generalization with label heterogeneity ($\alpha=0.5$). Best and second-best results are in \textbf{bold} and \underline{underlined}.}
\label{tab:dg}
\small
\setlength{\tabcolsep}{3.4pt}
\renewcommand{\arraystretch}{1.08}
\resizebox{\textwidth}{!}{%
\begin{tabular}{l|cccc|cc|cccccc|cc}
\toprule
\multirow{2}{*}{\textbf{Method}} & \multicolumn{6}{c|}{\textbf{Office-10}} & \multicolumn{8}{c}{\textbf{DomainNet}} \\
\cmidrule(lr){2-7}\cmidrule(lr){8-15}
 & $\to$ Caltech & $\to$ Amazon & $\to$ Webcam & $\to$ DSLR & Avg & $\Delta$ & $\to$ Clipart & $\to$ Infograph & $\to$ Painting & $\to$ Quickdraw & $\to$ Real & $\to$ Sketch & Avg & $\Delta$ \\
\midrule
FedAvg & 31.61 & 38.10 & 14.14 & \second{31.33} & 28.80 & -- & 37.26 & \second{23.87} & 33.75 & 34.12 & 30.59 & 27.93 & 31.25 & -- \\
COPA & \second{35.98} & \second{43.16} & 27.24 & 30.00 & \second{34.09} & $+5.29$ & 36.84 & 22.56 & 33.95 & 32.82 & 32.17 & 31.34 & 31.61 & $+0.36$ \\
FedGA & 21.70 & 31.47 & \best{31.03} & 23.33 & 26.88 & $-1.92$ & 36.11 & 22.69 & 34.92 & 38.44 & 31.81 & \second{32.25} & 32.70 & $+1.45$ \\
FedPLVM & 31.52 & 40.11 & 21.38 & 27.34 & 30.08 & $+1.28$ & 40.91 & 23.38 & 32.82 & 39.50 & 30.12 & \best{32.50} & 33.20 & $+1.95$ \\
FedRDN & 32.68 & 36.95 & 17.93 & 24.00 & 27.89 & $-0.91$ & 36.84 & 22.38 & 33.50 & 35.94 & 31.82 & 30.83 & 31.89 & $+0.64$ \\
F$^2$DC & 32.68 & 38.84 & 22.07 & 28.67 & 30.56 & $+1.76$ & 37.83 & 22.35 & 33.72 & 27.82 & 31.38 & 27.86 & 30.16 & $-1.09$ \\
FedDAP & \best{36.25} & 42.63 & 24.48 & 30.67 & 33.51 & $+4.71$ & \best{42.32} & \best{25.55} & \best{37.12} & \second{40.50} & \best{33.88} & 32.03 & \best{35.23} & $+3.98$ \\
\midrule
\cellcolor{blue!6}\textbf{FedDAP+} & \cellcolor{blue!6}32.50 & \cellcolor{blue!6}\best{45.26} & \cellcolor{blue!6}\second{28.28} & \cellcolor{blue!6}\best{34.00} & \cellcolor{blue!6}\best{35.01} & \cellcolor{blue!6}$+6.21$ & \cellcolor{blue!6}\second{42.21} & \cellcolor{blue!6}23.60 & \cellcolor{blue!6}\second{36.34} & \cellcolor{blue!6}\best{41.10} & \cellcolor{blue!6}\second{32.42} & \cellcolor{blue!6}31.52 & \cellcolor{blue!6}\second{34.53} & \cellcolor{blue!6}$+3.28$ \\
\bottomrule
\end{tabular}}
\end{table*}
\begin{figure*}[t]
\centering
\subfloat[DomainNet]{%
  \includegraphics[width=0.9\textwidth]{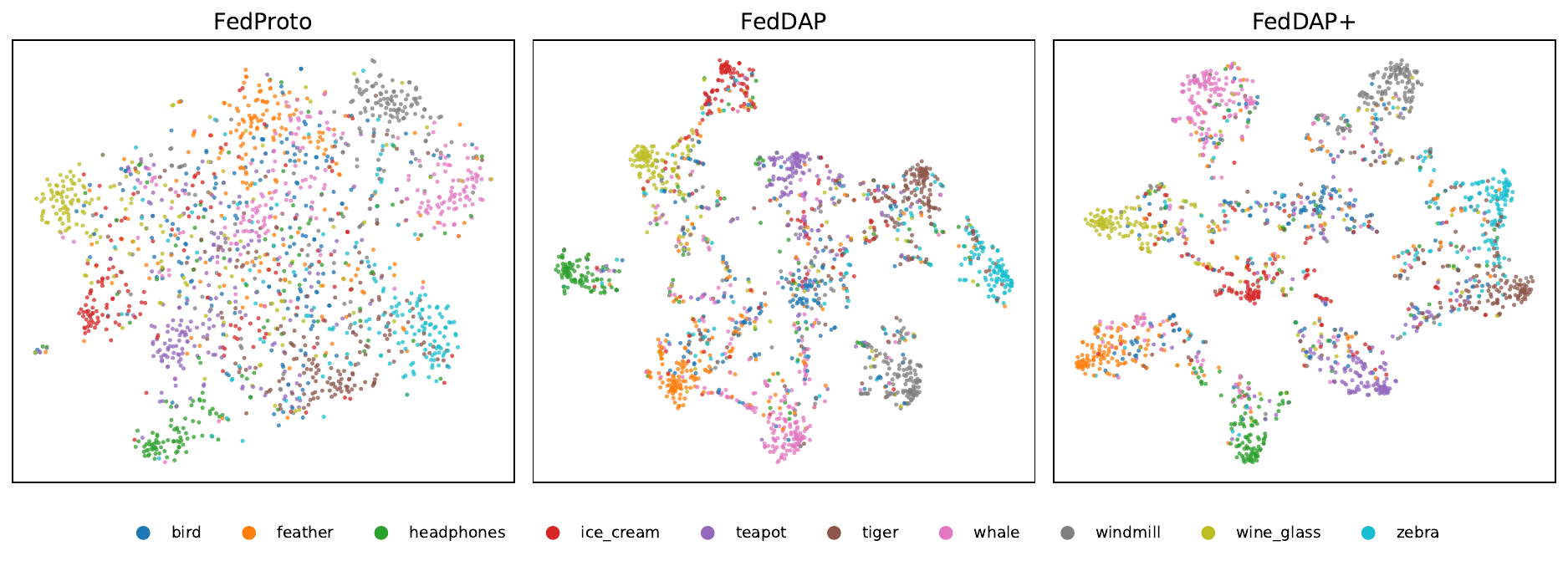}%
  \label{fig:tsne_domainnet}}
\\[1pt]
\subfloat[PACS]{%
  \includegraphics[width=0.9\textwidth]{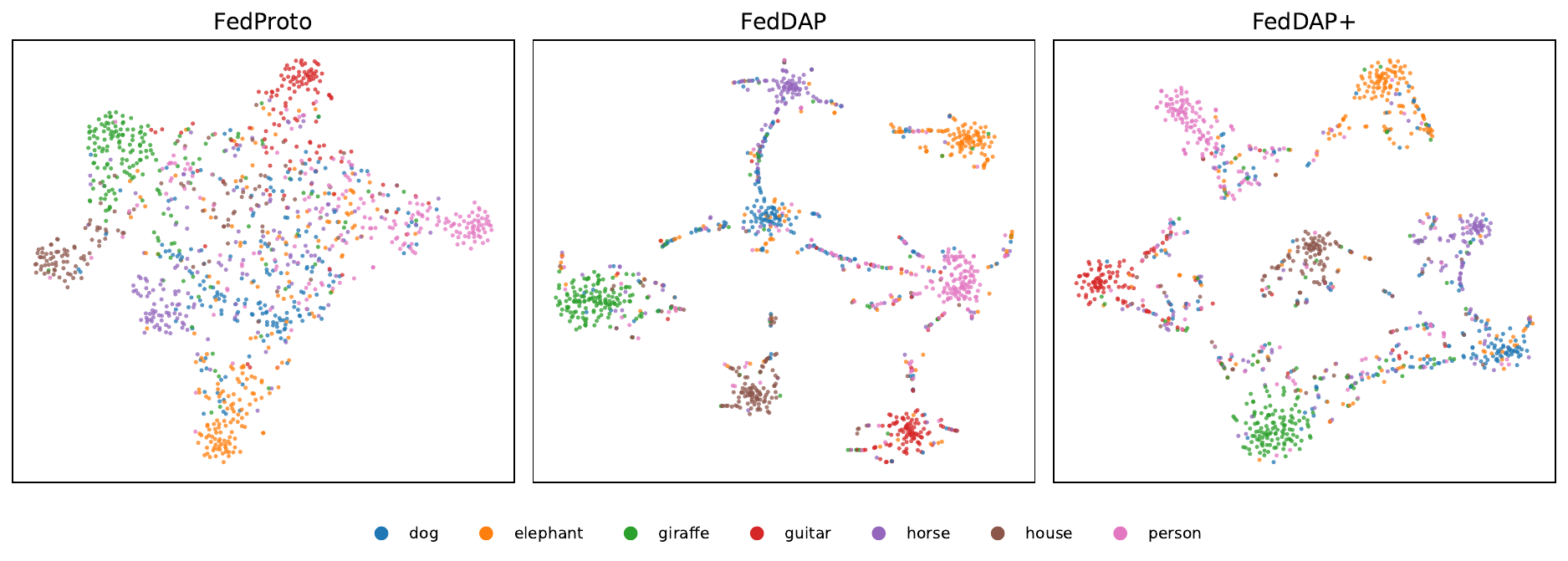}%
  \label{fig:tsne_pacs}}
\caption{t-SNE visualization of the features learned by FedProto, FedDAP, and FedDAP+ on (a) DomainNet and (b) PACS under $\alpha=0.5$. Colors denote classes.}
\label{fig:tsne}
\end{figure*}

\noindent\textbf{Baselines.}
We compare FedDAP+ against representative state-of-the-art FL methods, including conventional FL methods: \textbf{FedAvg} (AISTATS'17)~\cite{mcmahan2017communication}, \textbf{FedProx} (MLSys'20)~\cite{li2020federated_1}, and \textbf{MOON} (CVPR'21)~\cite{li2021model}, federated domain generalization and domain-shift methods: \textbf{COPA} (ICCV'21)~\cite{wu2021collaborative}, \textbf{FedGA} (CVPR'23)~\cite{zhang2023federated}, \textbf{FedRDN} (CVPR'25)~\cite{yan2025simple}, and \textbf{F$^2$DC} (CVPR'26)~\cite{Wang_2026_CVPR}, and prototype-based FL methods: \textbf{FedProto} (AAAI'22)~\cite{tan2022fedproto}, \textbf{FPL} (CVPR'23)~\cite{huang2023rethinking}, \textbf{FedPLVM} (NeurIPS'24)~\cite{wang2024taming}, \textbf{FedSA} (AAAI'25)~\cite{zhou2025fedsa} and \textbf{FedDAP} (CVPR'26)~\cite{Le_2026_CVPR}. For a fair comparison, FedProto is implemented with model parameter averaging.
\begin{table*}[t]
\centering
\caption{Ablation study of the components of FedDAP+. We report the average accuracy (\%) over domains under three levels of label heterogeneity $\alpha$. The best results are in \textbf{bold}.}
\label{tab:ablation}
\small
\setlength{\tabcolsep}{2.6pt}
\renewcommand{\arraystretch}{1.1}
\resizebox{\textwidth}{!}{%
\begin{tabular}{cccc|ccc|ccc|ccc}
\toprule
\multirow{2}{*}{$\mathcal{L}_{\mathrm{DPA}}$} & \multirow{2}{*}{$\mathcal{L}_{\mathrm{CPCL}}$} & \multirow{2}{*}{Refine.} & \multirow{2}{*}{$\mathcal{L}_{\mathrm{PCC}}$} & \multicolumn{3}{c|}{Office-10} & \multicolumn{3}{c|}{PACS} & \multicolumn{3}{c}{DomainNet} \\
 & & & & $\alpha{=}0.1$ & $\alpha{=}0.3$ & $\alpha{=}0.5$ & $\alpha{=}0.1$ & $\alpha{=}0.3$ & $\alpha{=}0.5$ & $\alpha{=}0.1$ & $\alpha{=}0.3$ & $\alpha{=}0.5$ \\
\midrule
 &  &  &  & 38.99 {\scriptsize$(-9.32)$} & 61.34 {\scriptsize$(-3.14)$} & 62.43 {\scriptsize$(-7.70)$} & 48.58 {\scriptsize$(-8.31)$} & 61.94 {\scriptsize$(-4.12)$} & 60.99 {\scriptsize$(-8.30)$} & 49.59 {\scriptsize$(-2.13)$} & 56.65 {\scriptsize$(-1.54)$} & 56.74 {\scriptsize$(-4.92)$} \\
 & $\checkmark$ & $\checkmark$ & $\checkmark$ & 42.33 {\scriptsize$(-5.98)$} & 59.69 {\scriptsize$(-4.79)$} & 64.91 {\scriptsize$(-5.22)$} & 46.88 {\scriptsize$(-10.01)$} & 63.19 {\scriptsize$(-2.87)$} & 59.04 {\scriptsize$(-10.25)$} & 48.16 {\scriptsize$(-3.56)$} & 55.19 {\scriptsize$(-3.00)$} & 56.76 {\scriptsize$(-4.90)$} \\
$\checkmark$ &  & $\checkmark$ & $\checkmark$ & 40.77 {\scriptsize$(-7.54)$} & 59.46 {\scriptsize$(-5.02)$} & 62.54 {\scriptsize$(-7.59)$} & 54.15 {\scriptsize$(-2.74)$} & 62.55 {\scriptsize$(-3.51)$} & 59.81 {\scriptsize$(-9.48)$} & 50.36 {\scriptsize$(-1.36)$} & 55.71 {\scriptsize$(-2.48)$} & 56.93 {\scriptsize$(-4.73)$} \\
$\checkmark$ & $\checkmark$ &  & $\checkmark$ & 37.60 {\scriptsize$(-10.71)$} & 61.99 {\scriptsize$(-2.49)$} & 65.68 {\scriptsize$(-4.45)$} & 52.46 {\scriptsize$(-4.43)$} & 65.26 {\scriptsize$(-0.80)$} & 64.31 {\scriptsize$(-4.98)$} & 48.30 {\scriptsize$(-3.42)$} & 56.88 {\scriptsize$(-1.31)$} & 60.41 {\scriptsize$(-1.25)$} \\
$\checkmark$ & $\checkmark$ & $\checkmark$ &  & 36.86 {\scriptsize$(-11.45)$} & 61.66 {\scriptsize$(-2.82)$} & 65.15 {\scriptsize$(-4.98)$} & 55.40 {\scriptsize$(-1.49)$} & \textbf{66.45} {\scriptsize$(+0.39)$} & 63.72 {\scriptsize$(-5.57)$} & 49.82 {\scriptsize$(-1.90)$} & \textbf{58.39} {\scriptsize$(+0.20)$} & 60.33 {\scriptsize$(-1.33)$} \\
\midrule
\rowcolor{blue!6}$\checkmark$ & $\checkmark$ & $\checkmark$ & $\checkmark$ & \textbf{48.31} & \textbf{64.48} & \textbf{70.13} & \textbf{56.89} & 66.06 & \textbf{69.29} & \textbf{51.72} & 58.19 & \textbf{61.66} \\
\bottomrule
\end{tabular}}
\end{table*}

\noindent\textbf{Implementation details.} We employ ResNet-10~\cite{he2016deep} as the backbone for DomainNet and Office-10, and ResNet-18 for PACS. All methods are trained for 100 communication rounds, with each client performing 10 local epochs per round. The batch size is set to 32 for DomainNet and Office-10 and 16 for PACS. We use top-1 classification accuracy as the evaluation metric and report the average accuracy across all domains. We set $\tau_{pcc}=1$ for all datasets and experimental settings. The reported accuracy is averaged over the last five communication rounds.
\subsection{Performance Comparison with SOTA methods}
\noindent\textbf{Performance comparison.} Table~\ref{tab:main} presents the classification performance of FedDAP+ and the competing methods on Office-10, PACS, and DomainNet under varying degrees of label heterogeneity. Overall, FedDAP+ consistently achieves the highest average accuracy across all datasets and heterogeneity settings, demonstrating its effectiveness in handling coupled domain and label heterogeneity. Under severe label heterogeneity ($\alpha=0.1$), FedDAP+ outperforms the strongest competing methods by 2.14\%, 0.50\%, and 0.18\% on Office-10, PACS, and DomainNet, respectively. These improvements remain consistent as $\alpha$ increases to 0.3 and 0.5, with particularly notable gains on Office-10, where FedDAP+ achieves 70.13\% average accuracy at $\alpha=0.5$, surpassing the second-best method by 3.77\%.
\begin{table*}[t]
\centering
\caption{Ablation study of the reliability-aware prototype refinement. We report the average accuracy (\%) over domains under three levels of label heterogeneity $\alpha$. The best results are in \textbf{bold}.}
\label{tab:refine_ablation}
\small
\setlength{\tabcolsep}{2.6pt}
\renewcommand{\arraystretch}{1.1}
\resizebox{\textwidth}{!}{%
\begin{tabular}{l|ccc|ccc|ccc}
\toprule
\multirow{2}{*}{Variant} & \multicolumn{3}{c|}{Office-10} & \multicolumn{3}{c|}{PACS} & \multicolumn{3}{c}{DomainNet} \\
 & $\alpha{=}0.1$ & $\alpha{=}0.3$ & $\alpha{=}0.5$ & $\alpha{=}0.1$ & $\alpha{=}0.3$ & $\alpha{=}0.5$ & $\alpha{=}0.1$ & $\alpha{=}0.3$ & $\alpha{=}0.5$ \\
\midrule
w/o refinement & 37.60 {\scriptsize$(-10.71)$} & 61.99 {\scriptsize$(-2.49)$} & 65.68 {\scriptsize$(-4.45)$} & 52.46 {\scriptsize$(-4.43)$} & 65.26 {\scriptsize$(-0.80)$} & 64.31 {\scriptsize$(-4.98)$} & 48.30 {\scriptsize$(-3.42)$} & 56.88 {\scriptsize$(-1.31)$} & 60.41 {\scriptsize$(-1.25)$} \\
\midrule
Uniform $\omega$ & 43.26 {\scriptsize$(-5.05)$} & 64.25 {\scriptsize$(-0.23)$} & 68.81 {\scriptsize$(-1.32)$} & 53.88 {\scriptsize$(-3.01)$} & \textbf{66.75} {\scriptsize$(+0.69)$} & 62.32 {\scriptsize$(-6.97)$} & 49.42 {\scriptsize$(-2.30)$} & 57.87 {\scriptsize$(-0.32)$} & 60.05 {\scriptsize$(-1.61)$} \\
Raw $\boldsymbol{\delta}$ & 42.53 {\scriptsize$(-5.78)$} & 60.57 {\scriptsize$(-3.91)$} & 66.20 {\scriptsize$(-3.93)$} & 55.85 {\scriptsize$(-1.04)$} & 64.88 {\scriptsize$(-1.18)$} & 63.00 {\scriptsize$(-6.29)$} & 48.34 {\scriptsize$(-3.38)$} & 57.44 {\scriptsize$(-0.75)$} & 60.22 {\scriptsize$(-1.44)$} \\
Fill-only ($\rho{=}1$) & 38.05 {\scriptsize$(-10.26)$} & 60.82 {\scriptsize$(-3.66)$} & 65.35 {\scriptsize$(-4.78)$} & 56.00 {\scriptsize$(-0.89)$} & 64.79 {\scriptsize$(-1.27)$} & 64.31 {\scriptsize$(-4.98)$} & 50.93 {\scriptsize$(-0.79)$} & 57.65 {\scriptsize$(-0.54)$} & 61.04 {\scriptsize$(-0.62)$} \\
Recon-only ($\rho{=}0$) & 42.00 {\scriptsize$(-6.31)$} & 62.89 {\scriptsize$(-1.59)$} & 67.93 {\scriptsize$(-2.20)$} & 53.96 {\scriptsize$(-2.93)$} & 65.97 {\scriptsize$(-0.09)$} & 61.87 {\scriptsize$(-7.42)$} & 48.37 {\scriptsize$(-3.35)$} & 56.14 {\scriptsize$(-2.05)$} & 60.22 {\scriptsize$(-1.44)$} \\
Absolute support
& 38.91 {\scriptsize$(-9.40)$}
& 61.39 {\scriptsize$(-3.09)$}
& 67.16 {\scriptsize$(-2.97)$}
& 53.10 {\scriptsize$(-3.79)$}
& 65.63 {\scriptsize$(-0.43)$}
& 66.01 {\scriptsize$(-3.28)$}
& 49.35 {\scriptsize$(-2.37)$}
& 56.53 {\scriptsize$(-1.66)$}
& 61.12 {\scriptsize$(-0.54)$} \\
\midrule
\rowcolor{blue!6}\textbf{FedDAP+ } & \textbf{48.31} & \textbf{64.48} & \textbf{70.13} & \textbf{56.89} & 66.06 & \textbf{69.29} & \textbf{51.72} & \textbf{58.19} & \textbf{61.66} \\
\bottomrule
\end{tabular}}
\end{table*}

Compared with FedDAP, FedDAP+ achieves consistent improvements across all heterogeneity settings, with notable
gains on Office-10 and under severe label heterogeneity on DomainNet. At $\alpha=0.1$, the average accuracy increases by 4.19\% and 3.59\% on Office-10 and DomainNet, respectively. The gain on Office-10 reaches 5.93\% at $\alpha=0.5$. These results suggest that reliability-aware prototype refinement effectively alleviates the limitations of incomplete and unreliable domain-specific prototypes, while prototype-guided classifier calibration helps mitigate the bias introduced by heterogeneous local label distributions. Furthermore, although the performance of most methods deteriorates as label heterogeneity becomes more severe, FedDAP+ maintains the best dataset-average accuracy across the evaluated settings. The gains are not uniform across individual domains: for example, at $\alpha=0.1$, FedDAP+ obtains 49.13\% on PACS Cartoon compared with 53.67\% for FedDAP, and at $\alpha=0.3$ it obtains 71.62\% on DomainNet Quickdraw compared with 74.12\%. These cases highlight remaining domain-level trade-offs despite the improvements in average accuracy.

\noindent\textbf{Performance under domain skew.}
For PACS, we adopt a revised evaluation protocol with disjoint training and test splits, whereas both training and evaluation samples were drawn from the original test split in our conference work~\cite{Le_2026_CVPR}. This accounts for the differences in the reported PACS results. We further evaluate FedDAP+ in the setting of our conference version, where clients differ only in domain and share the same label space. As shown in Table~\ref{tab:domain_skew}, FedDAP+ achieves the highest average accuracy on all three datasets, reaching 73.55\%, 71.10\%, and 65.48\% on Office-10, PACS, and DomainNet, outperforming FedAvg by 16.08\%, 4.77\%, and 5.89\%, respectively. FedDAP is the second-best method on all three datasets, and FedDAP+ still improves over it by 1.02\%, 0.47\%, and 0.28\%. Although no class--domain prototype is missing in this setting, the prototypes are not equally reliable, since the domains differ in the number of clients and samples. Performance gains are also observed across several individual domains. For instance, FedDAP+ improves over FedDAP on Webcam (70.69\% vs.\ 68.62\%) and DSLR (68.67\% vs.\ 65.33\%) on Office-10, and on Cartoon (73.80\% vs.\ 71.63\%) on PACS, where Webcam and Cartoon are each held by a single client. These results show that the proposed extensions do not compromise the performance of FedDAP when label heterogeneity is absent, and remain beneficial under domain skew alone.
 
\noindent\textbf{Generalization to unseen domains.}
We also evaluate the generalization ability of the learned global model on unseen domains under label heterogeneity ($\alpha=0.5$), following a leave-one-domain-out protocol in which the model is trained on the remaining domains and evaluated on the held-out domain. As shown in Table~\ref{tab:dg}, FedDAP+ achieves the best average accuracy on Office-10 (35.01\%), outperforming FedAvg by 6.21\% and the second-best method, COPA, by 0.92\%. On DomainNet, FedDAP+ obtains 34.53\%, which is higher than all baselines except FedDAP (35.23\%), and it achieves the best accuracy on the Quickdraw domain (41.10\%). The individual unseen-domain results are mixed: on Office-10, FedDAP+ improves over FedDAP on held-out Amazon (45.26\% versus 42.63\%) but trails on Caltech (32.50\% versus 36.25\%). On DomainNet, both FedDAP and FedDAP+ outperform the federated domain generalization methods COPA and FedGA by more than 1.8\%, indicating that domain-specific prototypes also help the model generalize to domains that are not observed during training. Unlike evaluation on observed domains, domain generalization tests transfer to domains for which no domain-specific training prototype is available. The modest gap relative to FedDAP on DomainNet suggests that the gains from refinement and calibration on observed domains do not always transfer to unseen ones, although FedDAP+ remains competitive while achieving higher average accuracy on the observed domains (Table~\ref{tab:main}).
 
\noindent\textbf{Convergence analysis.}
Fig.~\ref{fig:convergence} shows the average test accuracy across domains over communication rounds on Office-10, PACS, and DomainNet under $\alpha=0.5$. FedDAP+ converges at a speed comparable to the other prototype-based methods, indicating that the additional server-side refinement and classifier calibration do not substantially hinder convergence in terms of communication rounds. FedDAP+ maintains competitive accuracy throughout the later communication rounds and achieves favorable performance at the end of training. 
 \subsection{Ablation Study}
\label{subsec:ablation}
 \noindent\textbf{Effect of each component.}
Table~\ref{tab:ablation} reports the results obtained by removing each component of FedDAP+, where the first row, without any component, corresponds to FedAvg. Removing any component decreases the average accuracy in almost all settings, suggesting that the four components generally complement each other. Removing $\mathcal{L}_{\mathrm{DPA}}$ leads to the largest average drop (5.62\% over the nine settings), and in several settings this variant even falls below FedAvg, e.g., 46.88\% vs.\ 48.58\% on PACS at $\alpha=0.1$. This indicates that intra-domain alignment provides the basis on which the cross-domain contrastive learning and the classifier calibration operate. Removing $\mathcal{L}_{\mathrm{CPCL}}$ also causes a consistent drop (4.94\% on average), showing the benefit of exploiting same-class prototypes from other domains. For the two components introduced in this work, removing the reliability-aware refinement decreases the average accuracy by 3.76\%, and the decrease is largest under severe label heterogeneity on Office-10 and DomainNet (10.71\% and 3.42\% at $\alpha=0.1$), where limited class support can make the prototype estimates less reliable. Removing $\mathcal{L}_{\mathrm{PCC}}$ decreases the average accuracy by 3.22\%, with the largest drop on Office-10 at $\alpha=0.1$ (11.45\%), where the label heterogeneity is most severe. At $\alpha=0.3$ on PACS and DomainNet, removing $\mathcal{L}_{\mathrm{PCC}}$ slightly increases the accuracy (by 0.39\% and 0.20\%), showing that the benefit of calibration is not uniform across all settings. Although refinement and PCC individually degrade performance in some settings, their combination consistently improves upon FedDAP. Refinement alone modifies the semantic targets for feature alignment without explicitly calibrating the classifier, potentially leading to feature-classifier inconsistency. Conversely, PCC alone relies on incomplete or unreliable prototypes, which may provide inaccurate calibration guidance. Combining both components enables feature alignment and classifier calibration to benefit from the same refined domain-specific prototypes, promoting consistency between feature representations and decision boundaries.
 \begin{figure*}[t]
	\centering
	\includegraphics[width=\linewidth]{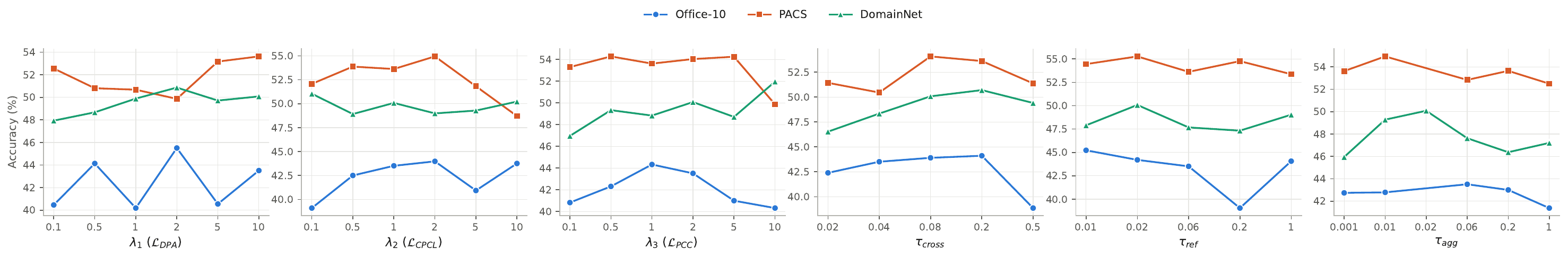}
\caption{Sensitivity analysis of FedDAP+ with respect to the loss weights $\lambda_1$, $\lambda_2$, and $\lambda_3$, and the temperature parameters $\tau_{\mathrm{cross}}$, $\tau_{\mathrm{ref}}$, and $\tau_{\mathrm{agg}}$ on Office-10, PACS, and DomainNet under label heterogeneity ($\alpha=0.1$).}
\label{fig:sensitivity} 
\end{figure*}
\noindent\textbf{Analysis of the refinement design.}
Table~\ref{tab:refine_ablation} analyzes the design choices of the reliability-aware prototype refinement. We consider five variants: \textit{Uniform $\omega$} assigns equal weights to all donor domains instead of the similarity-based weights in Eq.~\eqref{eq:recon}, \textit{Raw $\boldsymbol{\delta}$} computes the domain-style descriptor as the mean of the domain prototypes without subtracting the leave-one-domain-out class references in Eq.~\eqref{eq:uref}, \textit{Fill-only ($\rho{=}1$)} uses the reconstruction only for missing prototypes and keeps all observed prototypes unchanged, \textit{Recon-only ($\rho{=}0$)} replaces every prototype with its cross-domain reconstruction, and \textit{Absolute support} determines the reliability coefficient based on the absolute sample count as $\rho_{c,d}=n_{c,d}/(n_{c,d}+\kappa)$, with $\kappa=1$. The full design achieves the best accuracy in eight of the nine settings. The exception is PACS at $\alpha=0.3$, where uniform donor weights obtain 66.75\% versus 66.06\% for FedDAP+. Replacing the similarity-based weights with uniform weights decreases the average accuracy by 2.24\%, showing that donor domains with a similar style provide more suitable information for reconstruction. Using the raw domain mean as the descriptor leads to a larger decrease (3.08\% on average), and it is even lower than uniform weighting in six of the nine settings: without removing the class component, the descriptor is affected by the classes observed in each domain under label skew, so the resulting domain similarities become less reliable. The two blending variants show that both the observed and the reconstructed prototypes are needed. Fill-only performs close to the model without refinement on Office-10 at $\alpha=0.1$ (38.05\% vs.\ 37.60\%), indicating that, under severe skew, refining the weakly supported prototypes is as important as completing the missing ones. Conversely, Recon-only discards the reliable observations and decreases the accuracy in all settings, e.g., by 7.42\% on PACS at $\alpha=0.5$. Combining observed and reconstructed prototypes according to their relative sample support, as in Eq.~\eqref{eq:refine}, is generally beneficial across different settings. This finding is consistent with Fig.~\ref{fig:prototype_reliability}, where a considerable proportion of class--domain prototypes remains weakly supported even under less severe label heterogeneity. Compared with absolute sample-support weighting, our relative sample-support weighting consistently achieves higher accuracy across all nine settings, with an average improvement of 3.06\%. The largest improvement is observed on Office-10 at $\alpha=0.1$ (9.40\%). These results demonstrate the benefit of accounting for the relative sample support of the same class across different domains when determining the contribution of reconstructed prototypes.

\noindent\textbf{Hyperparameter sensitivity analysis.} Fig.~\ref{fig:sensitivity} illustrates the sensitivity of FedDAP+ to the loss weights $\lambda_1$, $\lambda_2$, and $\lambda_3$, which control the contributions of DPA, CPCL, and PCC, respectively, as well as the temperature parameters $\tau_{\mathrm{cross}}$, $\tau_{\mathrm{ref}}$, and $\tau_{\mathrm{agg}}$. Regarding the loss weights, the optimal value of $\lambda_1$ varies across datasets, suggesting that the preferred strength of intra-domain alignment is dataset dependent. For $\lambda_2$, moderate values generally yield favorable performance, particularly on Office-10 and PACS, indicating the importance of balancing intra-domain alignment and cross-domain contrastive learning. Similarly, moderate values of $\lambda_3$ provide effective classifier calibration on Office-10 and PACS, whereas DomainNet benefits from stronger calibration. Regarding the temperature parameters, moderate values of $\tau_{\mathrm{cross}}$ generally achieve better performance, as an excessively large temperature weakens the discrimination between positive and negative prototypes. For $\tau_{\mathrm{ref}}$ and $\tau_{\mathrm{agg}}$, relatively small temperature values tend to yield favorable results, highlighting the importance of distinguishing the contributions of different domains during prototype reconstruction and those of different local prototypes during aggregation. Overall, FedDAP+ achieves competitive performance across a range of hyperparameter configurations, although the optimal values vary with the characteristics of each dataset.
\subsection{Analysis of Prototype Reliability}
 \label{subsec:prototype_quality}
\begin{figure*}[t]
\centering
\includegraphics[width=\linewidth]{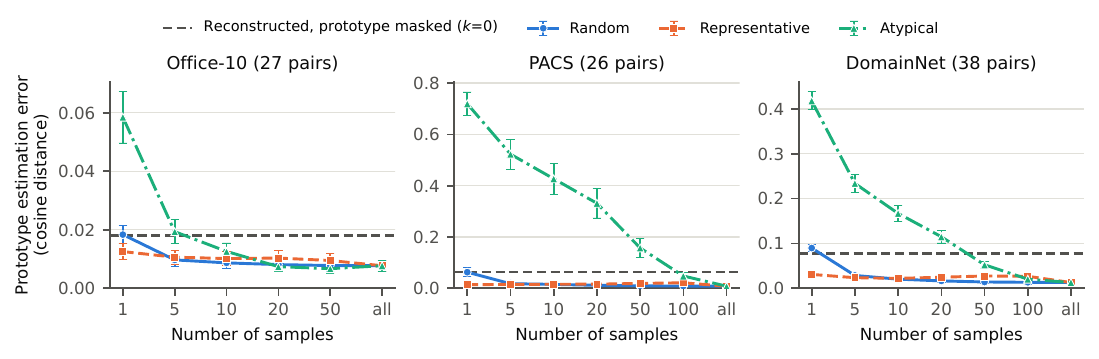}
\caption{Effect of sample support and representativeness on prototype estimation quality under label heterogeneity ($\alpha\in\{0.1,0.3,0.5\}$). Results are pooled over 27, 26, and 38 class--domain pairs across the three heterogeneity levels on Office-10, PACS, and DomainNet, respectively. The dashed lines indicate the reconstruction error when the target prototypes are artificially masked.}
\label{fig:prototype_estimation}
\end{figure*}
To investigate the reliability assumption in Eq.~\eqref{eq:rho}, we examine prototype estimation under different sample sizes and sampling strategies across three levels of label heterogeneity ($\alpha\in\{0.1,0.3,0.5\}$). Fig.~\ref{fig:prototype_estimation} reports the cosine distance to the reference class--domain prototypes using randomly selected, representative, and atypical samples. Representative samples yield relatively small estimation errors even with limited sample support, whereas atypical samples exhibit substantially larger errors, particularly on PACS and DomainNet. Increasing the sample size generally reduces the estimation error, indicating that prototype quality depends on both sample support and sample representativeness. We further evaluate the proposed cross-domain reconstruction by artificially masking well-supported class--domain prototypes. As indicated by the dashed lines, the reconstructed prototypes provide more accurate estimates than those constructed from small atypical subsets across all three datasets. However, prototypes estimated from representative or sufficiently large sample sets generally exhibit lower errors than the reconstructed ones. These observations motivate our reliability-aware refinement, which exploits complementary cross-domain information while preserving well-supported observations.
\subsection{Analysis of Prototype-Guided Classifier Calibration}
\begin{figure}[t]
\centering
\includegraphics[width=\linewidth]{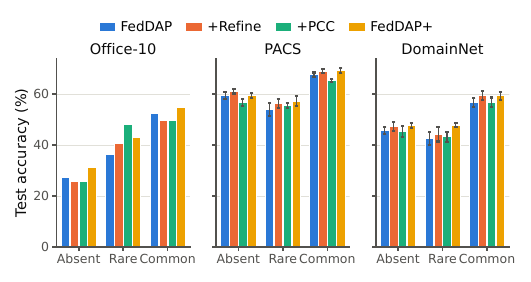}
\caption{Class-wise performance comparison of FedDAP+ and its variants with prototype refinement and PCC on Office-10, PACS, and DomainNet under label heterogeneity ($\alpha=0.1$). Classes are categorized into absent ($r_c=0$), rare ($0<r_c<0.25$), and common ($r_c\geq0.25$) groups according to their local sample support.}
\label{fig:classwise_performance}
\end{figure}
To further investigate the effectiveness of PCC, we examine classification performance across three groups of classes according to their local sample support: absent ($r_c=0$), rare ($0<r_c<0.25$), and common ($r_c\geq0.25$), where $r_c$ denotes the relative sample proportion defined in Section~\ref{subsubsec:calib}. As shown in Fig.~\ref{fig:classwise_performance},
applying PCC alone substantially improves the accuracy of rare classes on Office-10 but decreases that of absent and common
classes. Similar trade-offs are observed on PACS, suggesting that calibration using unrefined prototypes may provide
inaccurate guidance. By incorporating prototype refinement, FedDAP+ alleviates these trade-offs and generally improves performance across different class groups. Particularly,
FedDAP+ improves rare-class accuracy over FedDAP across all three datasets. These results further demonstrate the complementarity of prototype refinement and PCC in addressing classifier bias under coupled domain and label heterogeneity.
\subsection{Feature Visualization}
\label{subsec:visualization}
 
Fig.~\ref{fig:tsne} visualizes the features learned by FedProto, FedDAP, and FedDAP+ on DomainNet and PACS using t-SNE. With FedProto, the features of different classes overlap substantially, which is consistent with the potential semantic dilution caused by aggregating prototypes across domains. FedDAP and FedDAP+ both produce more separated class clusters by aligning features with domain-specific prototypes. On DomainNet, FedDAP+ shows qualitatively more distinct clusters for several classes, whereas some classes in FedDAP remain mixed near the center of the embedding. On PACS, FedDAP and FedDAP+ both form compact clusters for most classes. % TODO: add a separability score (e.g., silhouette or kNN accuracy) if you want a quantitative statement

\section{Conclusion}
In this work, we propose FedDAP+ to address coupled domain and label heterogeneity in federated learning. FedDAP+ combines reliability-aware prototype refinement, which reconstructs missing class--domain prototypes and refines weakly supported ones, with prototype-guided classifier calibration, which uses the refined prototypes to provide supervision for locally rare or absent classes. Experiments on Office-10, PACS, and DomainNet show that FedDAP+ achieves the highest average accuracy across the evaluated levels of label heterogeneity and remains effective under domain shift alone. Ablation studies support the overall benefits of the proposed components, while the unseen-domain results reveal that improvements on observed domains do not always transfer to unseen domains.

\bibliographystyle{IEEEtran}
\bibliography{TPAMI}

\vfill

\end{document}